\documentclass{article}

\usepackage[preprint]{neurips_2026}

\usepackage[utf8]{inputenc}
\usepackage[T1]{fontenc}
\usepackage{hyperref}
\usepackage{url}
\usepackage{booktabs}
\usepackage{amsfonts}
\usepackage{amsmath}
\usepackage{amssymb}
\usepackage{mathtools}
\usepackage{nicefrac}
\usepackage{microtype}
\usepackage{xcolor}
\usepackage{graphicx}
\usepackage{flafter}
\usepackage{subcaption}
\usepackage{multirow}
\usepackage{adjustbox}
\usepackage{tikz}
\usetikzlibrary{shapes, arrows, positioning, calc, decorations.pathreplacing}
\usepackage{algorithm}
\usepackage{algpseudocode}

\hypersetup{
  pdfauthor={Tobias Kerner},
  pdftitle={Deep Latent State Propagation for Autoregressive Transformers},
  colorlinks=true,
  linkcolor=blue!55!black,
  citecolor=blue!55!black,
  urlcolor=blue!55!black,
}

\newcommand{\modelname}{DLSP}
\newcommand{\nostate}{\textsc{NoState}}
\newcommand{\neumann}{\textsc{Neumann}}
\newcommand{\neumannfour}{\textsc{Neumann-4}}
\newcommand{\bptt}{\textsc{Reverse-BPTT}}

\newcommand{\Lpre}{L_{\mathrm{pre}}}
\newcommand{\Lcore}{L_{\mathrm{core}}}
\newcommand{\Lcoda}{L_{\mathrm{coda}}}

\newcommand{\Wsw}{W_{\mathrm{sw}}}
\newcommand{\corefn}{\mathcal{F}_{\theta}}
\newcommand{\shiftop}{\mathcal{S}}
\newcommand{\adjop}{\mathcal{A}}
\newcommand{\Sin}{S_{\mathrm{in}}}
\newcommand{\Sout}{S_{\mathrm{out}}}

\newcommand{\rhost}{\rho_{\mathrm{st}}}

\newcommand{\rstpre}{r_{\mathrm{st/pre}}}

\title{Deep Latent State Propagation for Autoregressive Transformers}

\author{%
  Tobias Kerner \\
  \href{https://orcid.org/0009-0008-5485-1018}{\texttt{orcid.org/0009-0008-5485-1018}}
}

\begin{document}

\maketitle

\begin{abstract}
We introduce Deep Latent State Propagation (\modelname{}), a doubled-width Prelude--Core--Coda autoregressive Transformer that passes a continuous latent state directly from near the output of one token to near the input of the next alongside causal self-attention. To train \modelname{} without distorting its sequential forward trajectory, we compare a parallel $W$-term Neumann backward solver (\neumannfour{}) and a batched exact reverse-time BPTT baseline (\bptt{}) against an identical stateless control (\nostate{}) across $35\text{M}$ and $125\text{M}$ models trained on $20\text{B}$ tokens. Carrying a latent state lowers pretraining perplexity by $10.5\%$--$12.4\%$, carries that gain through instruction tuning, and improves $125\text{M}$ zero-shot accuracy by up to $+1.28$~pp at no additional per-token decode compute, at the cost of slower prompt prefill and per-step training. During initial constant-LR pretraining, higher token efficiency offsets solver overhead, requiring $13\%$ fewer total training FLOPs to match \nostate{}'s Stage-0 loss and reaching wall-clock parity at $125\text{M}$ on RTX~5090 runs ($1.04\times$ projected on RTX~4090). Compared to exact \bptt{}, \neumannfour{} matches validation loss while running over $2\times$ faster per full-context step ($1.7\times$--$1.9\times$ end-to-end on packed runs) with less than half the peak memory. At inference, zero-retraining parallel Picard iteration accelerates single-prompt prefill by up to $20\times$. Finally, we discuss the alignment-monitoring risk posed by carrying continuous latent states across tokens outside the discrete text stream.

\end{abstract}

\section{Introduction}
\label{sec:introduction}

In a standard autoregressive Transformer \citep{vaswani2017attention}, every new token enters the network as a single token embedding and can only access past context indirectly through causal self-attention. Although attention excels at content-based retrieval over long contexts, using query--key matching layer by layer to reconstruct ongoing short-term context from the immediately preceding token is indirect, and early layers cannot read the deeper representations that the previous token already computed higher in the stack. Linear RNNs, state-space models, and their attention hybrids \citep{peng2023rwkv, gu2024mamba, dao2024mamba2, de2024griffin} pass horizontal states across tokens, but each layer only reads its own state from the previous step and never sees what deeper layers computed afterward. On the other hand, recurrent-depth Transformers \citep{dehghani2019universal, geiping2025scaling, zhu2025ouro} loop vertically across depth at each token position without passing a dedicated continuous state vector directly from one token to the next. Here we explore a direct alternative by handing a continuous latent state from near the output of one token directly to near the input of the next, and letting a deep multi-layer Transformer update it alongside full causal self-attention.

Training such a deep token-to-token recurrence at scale is difficult. Naive sequential backpropagation through time (BPTT) serializes both the forward and backward passes and causes activation memory to grow linearly with sequence length. Recent token-recurrent Transformers avoid exact BPTT for deep cross-layer feedback by approximating the forward state trajectory during training through few-pass Jacobi iterations, interleaved rollouts, or teacher-forced state supervision \citep{huang2026lrt, cai2026t2mlr, wang2026fullbandwidth, tirosh2026lift}. Approximating the forward pass can lose accuracy, create train--inference mismatch, or require an external teacher model. Without an exact full-document BPTT reference at standard training context lengths, it also remains unclear how much quality a truncated backward solver actually gives up.

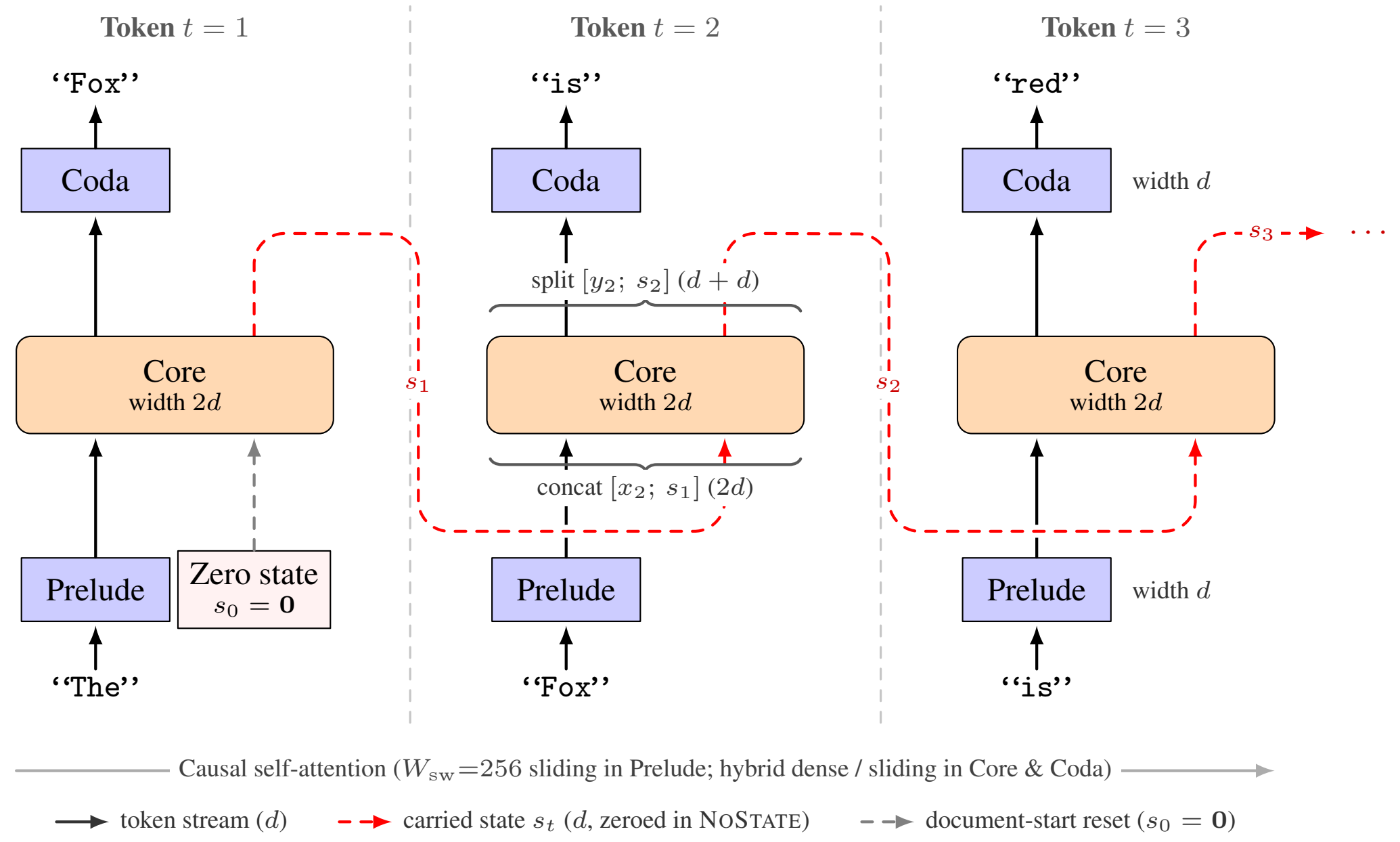
\begin{figure}[t]
\centering
\adjustbox{max width=\textwidth}{%
\pgfdeclarelayer{foreground}%
\pgfsetlayers{main,foreground}%
\begin{tikzpicture}[
    >=latex,
    line cap=round, line join=round,
    coreblock/.style={
        rectangle, draw, fill=orange!30,
        minimum width=3.10cm, minimum height=0.95cm,
        rounded corners, font=\small, align=center
    },
    outerblock/.style={
        rectangle, draw, fill=blue!20,
        minimum width=1.45cm, minimum height=0.62cm,
        font=\small, align=center
    },
    stateinit/.style={
        rectangle, draw, fill=pink!20,
        minimum width=1.45cm, minimum height=0.62cm,
        font=\small, align=center
    },
    toklabel/.style={
        font=\small\ttfamily, inner sep=2pt
    },
    colhdr/.style={
        font=\footnotesize\bfseries, text=black!65
    },
    dimbrace/.style={
        decorate, decoration={brace, amplitude=3.2pt}, thick, black!65
    },
    dimlabel/.style={
        font=\scriptsize, text=black!80, inner sep=1.5pt
    },
    arrow/.style={->, thick, shorten >=1pt},
    initarrow/.style={->, dashed, thick, gray, shorten >=1pt},
    statearrow/.style={->, dashed, thick, red, rounded corners=3mm, shorten >=1pt},
    statearrowbridge/.style={
        statearrow,
        preaction={draw=white, line width=3.6pt, rounded corners=3mm, shorten >=3pt}
    },
    divider/.style={dashed, gray!45, line width=0.6pt},
]

\def\colsep{4.60}
\def\portdx{0.775}

\foreach \idx/\x/\inTok/\outTok/\tLbl in {%
    1/0/The/Fox/{t=1},%
    2/\colsep/Fox/is/{t=2},%
    3/{2*\colsep}/is/red/{t=3}%
}{
    \node[colhdr] (hdr\idx) at (\x, 6.45) {Token $\tLbl$};

    \begin{pgfonlayer}{foreground}
        \node[coreblock] (core\idx) at (\x, 2.95) {Core\\[-2pt]{\scriptsize width $2d$}};
    \end{pgfonlayer}

    \coordinate (c\idx_inL)  at ($(core\idx.south) + (-\portdx, 0)$);
    \coordinate (c\idx_inR)  at ($(core\idx.south) + ( \portdx, 0)$);
    \coordinate (c\idx_outL) at ($(core\idx.north) + (-\portdx, 0)$);
    \coordinate (c\idx_outR) at ($(core\idx.north) + ( \portdx, 0)$);

    \node[outerblock] (pre\idx) at (\x - \portdx, 0.95) {Prelude};

    \node[toklabel] (in\idx) at (\x - \portdx, 0.00) {``\inTok''};

    \node[outerblock] (coda\idx) at (\x - \portdx, 4.95) {Coda};

    \node[toklabel] (out\idx) at (\x - \portdx, 5.90) {``\outTok''};

    \draw[arrow] (in\idx.north) -- (pre\idx.south);
    \draw[arrow] (pre\idx.north) -- (c\idx_inL);
    \draw[arrow] (c\idx_outL) -- (coda\idx.south);
    \draw[arrow] (coda\idx.north) -- (out\idx.south);
}

\node[stateinit] (s0) at (\portdx, 0.95) {Zero state\\[-2pt]{\scriptsize $s_0 = \mathbf{0}$}};
\draw[initarrow] (s0.north) -- (c1_inR);

\draw[divider] (\colsep/2, -0.35) -- (\colsep/2, 6.65);
\draw[divider] (1.5*\colsep, -0.35) -- (1.5*\colsep, 6.65);

\draw[statearrowbridge]
    (c1_outR)
    -- ++(0, 1.00)
    -- (\colsep/2 + 0.08, 4.425)
    -- (\colsep/2 + 0.08, 1.52)
    -| (c2_inR);
\node[font=\scriptsize, text=red!80!black, fill=white, inner sep=1.8pt]
    at (\colsep/2 + 0.08, 2.95) {$s_1$};

\draw[statearrowbridge]
    (c2_outR)
    -- ++(0, 1.00)
    -- (1.5*\colsep + 0.08, 4.425)
    -- (1.5*\colsep + 0.08, 1.52)
    -| (c3_inR);
\node[font=\scriptsize, text=red!80!black, fill=white, inner sep=1.8pt]
    at (1.5*\colsep + 0.08, 2.95) {$s_2$};

\draw[statearrow]
    (c3_outR)
    -- ++(0, 1.00)
    -- ++(1.30, 0)
    node[right=2pt, font=\small, text=red!80!black] {$\cdots$};
\node[font=\scriptsize, text=red!80!black, fill=white, inner sep=1.5pt]
    at ($(c3_outR) + (0.65, 1.00)$) {$s_3$};

\draw[dimbrace, decoration={brace, mirror, amplitude=3.2pt}]
    ($(core2.south west) + (0.04, -0.24)$) -- ($(core2.south east) + (-0.04, -0.24)$);
\node[dimlabel, fill=white, inner sep=1.5pt]
    at (\colsep, 1.94) {concat $[x_2;\, s_1]$ ($2d$)};

\draw[dimbrace]
    ($(core2.north west) + (0.04, 0.24)$) -- ($(core2.north east) + (-0.04, 0.24)$);
\node[dimlabel, fill=white, inner sep=1.5pt]
    at (\colsep, 3.96) {split $[y_2;\, s_2]$ ($d + d$)};

\node[dimlabel, right=4pt of coda3.east] {width $d$};
\node[dimlabel, right=4pt of pre3.east] {width $d$};

\coordinate (barL) at (-1.55, -0.82);
\coordinate (barR) at (2*\colsep + 1.55, -0.82);
\draw[->, thick, gray!65] (barL) -- (barR);
\node[font=\scriptsize, text=black!75, fill=white, inner sep=2.5pt]
    at (\colsep, -0.82) {Causal self-attention ($\Wsw{=}256$ sliding in Prelude; hybrid dense / sliding in Core \& Coda)};

\node[font=\scriptsize, text=black!80, anchor=north] at (\colsep, -1.08) {%
    \tikz[baseline=-0.5ex]{\draw[arrow] (0,0) -- (0.55,0);} token stream ($d$)\qquad
    \tikz[baseline=-0.5ex]{\draw[statearrow] (0,0) -- (0.55,0);} carried state $s_t$ ($d$, zeroed in \nostate)\qquad
    \tikz[baseline=-0.5ex]{\draw[initarrow] (0,0) -- (0.55,0);} document-start reset ($s_0 = \mathbf{0}$)%
};

\end{tikzpicture}
}
\caption{Unrolled \modelname{} architecture across three tokens. Each token passes through a width-$d$ Prelude, concatenates with the previous token's carried state $s_{t-1}$ (initialized to $\mathbf{0}$ at every document start) into a doubled-width ($2d$) Core, and splits into a width-$d$ Coda input and the next carried state $s_t$. Causal self-attention remains active across all sections, while \nostate{} zeroes $s_{t-1}$ with identical parameters.}
\label{fig:architecture}
\end{figure}

We introduce Deep Latent State Propagation (\modelname{}), which splits a causal Transformer into a width-$d$ Prelude, a doubled-width ($2d$) multi-layer Core, and a width-$d$ Coda (Section~\ref{sec:architecture}, Figure~\ref{fig:architecture}). Placing the state handoff after the Prelude and before the Coda keeps the carried vector inside the model's latent workspace rather than near the raw token embeddings or the final logit projection. Doubling the Core width gives the Prelude output and the previous token's state dedicated channels inside standard causal attention and MLP layers, avoiding additive mixing or hand-crafted RNN gates. To train \modelname{} without distorting the forward trajectory, we record the sequential states without gradients and compute parameter gradients in parallel with a $W$-term truncated Neumann solver (\neumannfour{}, Section~\ref{sec:training_phases}, Phase~3a). To measure what this truncation gives up, we also build a batched exact full-document \bptt{} solver at $T{=}2{,}048$ (Phase~3b).

Across 35M and 125M models trained on 20B tokens, we compare \neumannfour{} and exact \bptt{} against a strictly matched stateless baseline (\nostate{}) with identical parameters and per-token forward FLOPs. Carrying a latent state cuts held-out pretraining perplexity by $10.5\%$--$12.4\%$, carries through instruction tuning, and lifts 125M zero-shot accuracy by up to $+1.28$~pp with zero extra decode FLOPs. During initial constant-LR pretraining (Stage~0), \neumannfour{} matches \nostate{} in $13\%$ fewer training FLOPs and reaches wall-clock parity at 125M on RTX~5090 runs ($1.04\times$ projected on RTX~4090). Across full 20B runs, \neumannfour{} matches exact \bptt{}'s validation loss while running over $2\times$ faster per full-context step ($1.7\times$--$1.9\times$ end-to-end on packed runs) with less than half the peak memory. At inference, \modelname{} matches \nostate{}'s single-token decode speed, and parallel Picard iteration accelerates single-prompt prefill by up to $20\times$ without retraining.

Our contributions are as follows.
\begin{itemize}
\item \textbf{Architecture (Section~\ref{sec:architecture}).} We introduce \modelname{}, a doubled-width Prelude--Core--Coda Transformer that propagates an unconstrained $d$-dimensional state across tokens alongside causal self-attention.
\item \textbf{Training Solvers (Section~\ref{sec:training_phases}).} We pair faithful-forward state recording with a parallel $W$-term Neumann solver (\neumannfour{}) and a batched exact $T{=}2{,}048$ \bptt{} reference solver.
\item \textbf{Empirical and Systems Study (Section~\ref{sec:results}).} Across 35M and 125M models, we quantify perplexity, benchmark, and compute gains over an iso-parameter \nostate{} control, ablate the Neumann window~$W$, and evaluate decode parity and parallel Picard prefill.
\item \textbf{Diagnostics and Safety Risks (Sections~\ref{sec:results_solver} and~\ref{sec:risks}).} We analyze carried-state utilization and optimization stability, and discuss the alignment-monitoring risks of propagating continuous states outside the visible token stream.
\end{itemize}

\section{Architecture and Scalable Recurrent Training}
\label{sec:method}

\subsection{Token-Recurrent Doubled-Width Architecture}
\label{sec:architecture}

\modelname{} splits a causal Transformer into three sequential sections: a width-$d$ Prelude ($\Lpre$ layers), a doubled-width $2d$ Core ($\Lcore$ layers), and a width-$d$ Coda ($\Lcoda$ layers), followed by a final LayerNorm and a weight-tied vocabulary head (Figure~\ref{fig:architecture}, Eqs.~\ref{eq:prelude}--\ref{eq:coda}).
Unlike recurrent-depth Transformers that loop multiple times per token \citep{geiping2025scaling}, each Core layer runs only once per token. At position~$t$, the Core receives the width-$2d$ concatenation $[x_t;\, s_{t-1}]$ of the Prelude output $x_t$ and the previous token's latent state $s_{t-1}$ (initialized to $s_0 = \mathbf{0}$ at every document start). It splits its $2d$ output into $y_t$, passed to the Coda for next-token prediction, and $s_t$, propagated as the latent state to the next token. Concatenating $[x_t;\, s_{t-1}]$ in width~$2d$ gives the carried latent state its own dedicated channel bandwidth inside standard unmodified Transformer blocks, avoiding custom gating cells or competition with the token stream's subspace. Keeping the outer Prelude and Coda at width~$d$ keeps token embeddings and the vocabulary head compact, builds contextualized token representations before state fusion, and allows both outer sections to run fully in parallel during sequential state recording.

\begin{align}
    X &= \mathrm{Prelude}\!\left(\sqrt{d}\,\mathbf{E}(u_{1:T})\right) \in \mathbb{R}^{T \times d},
    \label{eq:prelude} \\
    \big[y_t;\, s_t\big] &= \corefn\!\left(\big[x_t;\, s_{t-1}\big],\, \mathrm{KV}_{\le t}\right) \in \mathbb{R}^{2d},
    \qquad s_0 = \mathbf{0},
    \label{eq:core_step} \\
    h_t &= \mathrm{LayerNorm}\!\left(\mathrm{Coda}(y_{1:T})_t\right) \in \mathbb{R}^{d},
    \label{eq:coda}
\end{align}
where $u_{1:T}$ are the input token IDs of a length-$T$ sequence, $\mathbf{E}$ is the token embedding matrix, $\theta$ denotes the Core parameters, $\mathrm{KV}_{\le t}$ is the causal key/value history within the same document, and $h_t$ is the pre-head representation mapped to logits by the weight-tied vocabulary head.

To match the $2d$ Core width, we also double its attention heads ($2H$) and SwiGLU MLP \citep{shazeer2020glu} width ($8d$) relative to the width-$d$ Prelude and Coda ($H$ heads, $4d$ MLP), keeping head dimension ($d_h = 64$) and Grouped-Query Attention (GQA; \citealt{ainslie2023gqa}) group size ($g = 4$) uniform across all sections and scales. Every layer uses a Sandwich RMSNorm block \citep{geiping2025scaling, zhang2019rmsnorm} with inverse-square-root residual scaling $\alpha = 1/\sqrt{\Lpre + \Lcore + \Lcoda}$ \citep{noci2022signal}, mapping a layer input $z$ to $z_{\mathrm{out}}$ as

\begin{equation}
\begin{aligned}
    z' &= \mathrm{RMSNorm}_2\!\big(\alpha\,\mathrm{Attn}(\mathrm{RMSNorm}_1(z)) + z\big), \\
    z_{\mathrm{out}} &= \mathrm{RMSNorm}_4\!\big(\alpha\,\mathrm{MLP}(\mathrm{RMSNorm}_3(z')) + z'\big).
\end{aligned}
    \label{eq:sandwich}
\end{equation}

All sections use hybrid GQA, combining dense layers with sliding-window layers ($\Wsw = 256$) equipped with a learned FP32 virtual attention sink bias (cf.\ \citealt{xiao2024streamingllm}). The Prelude uses sliding-window layers only, while the Core and Coda repeat a [dense, sliding, sliding] pattern. All layers use Q/K biases, RoPE (base $50{,}000$; \citealt{su2024roformer}), and truncated-normal Takase initialization \citep{takase2025spike}, with full details in Appendix~\ref{app:backbone_optimizations}.

The \nostate{} comparison model uses the exact same architecture and standard parallel Transformer training, differing only by deactivating the Core's latent state input and output ($s_{t-1} = \mathbf{0}$). Keeping the doubled-width Core leaves 2.06\%--2.34\% of parameters unused across our 35M and 125M scales (0.56\%--0.64\% with exact zero gradient, Table~\ref{tab:scaling_ladder}), as the first Core layer's attention projection immediately mixes into all $2d$ channels and leaves only boundary input/output slices inactive. Accepting this small unused fraction instead of altering the baseline's width, depth, or embedding share avoids unrelated architectural differences and cleanly isolates the effect of inter-token state carry.

\subsection{Training Phases}
\label{sec:training_phases}

\begin{figure}[t]
\centering
\includegraphics[width=\linewidth]{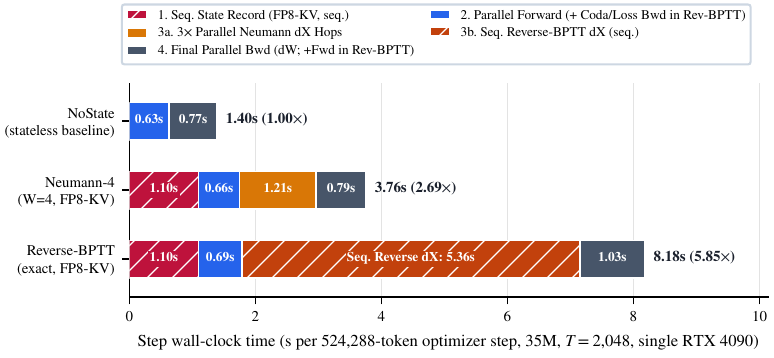}
\caption{Measured training-step wall-clock breakdown per $524{,}288$-token optimizer step ($35\text{M}$, $T{=}2{,}048$, single RTX~4090, \texttt{bf16-mixed}, \texttt{torch.compile}).}
\label{fig:step_timeline}
\end{figure}

Relative to \nostate{}, carrying the latent state adds virtually no overhead to single-token autoregressive decoding, since only one width-$d$ vector is retained alongside the KV cache. However, the recurrent state coupling makes both exact prompt prefill (accelerated via parallel Picard iteration at inference in Section~\ref{sec:results} and Appendix~\ref{app:context_scaling}) and part of training sequential. We compare two stateful training solvers on identical \modelname{} architectures: \neumann{}, our fast parallel approximation that limits state-gradient backpropagation to a fixed window of $W$ terms, and \bptt{}, an exact full-document backpropagation solver, against the \nostate{} baseline. Both stateful solvers decouple sequential state calculation from parallel forward and backward passes by splitting each training step into four phases: state recording, forward pass, state-gradient propagation (\neumann{} or \bptt{}), and final backward pass (Figure~\ref{fig:step_timeline}).

\paragraph{Phase 1: Sequential State Recording.}
Skipped by \nostate{}. Phase~1 begins after the Prelude processes all $T$ tokens in parallel to produce $X = [x_1, \dots, x_T]$. Because each Core step depends on the previous latent state $s_{t-1}$, we run a lightweight sequential forward pass through the Core without calculating gradients or saving activations, recording only each token's incoming latent state $\Sin = [s_0, \dots, s_{T-1}]$ (reset to $\mathbf{0}$ at every document boundary). To keep the GPU saturated, we unpack sequences into individual documents, sort them by length, and record their states together in large batches. To save VRAM and memory bandwidth, we quantize the temporary recording KV cache to dynamic FP8 E4M3, introducing negligible state error (Appendix~\ref{app:solver_verification}, Table~\ref{tab:solver_verification}).

Parallel fixed-point solvers such as Picard iteration \citep{song2021parallel, shih2023parallel} can approximate Phase~1 faster at longer contexts once weights have stabilized (Section~\ref{sec:results_systems}). However, Picard cannot replace Phase~1 from step~0 because unstabilized weights cause it to diverge with exploding state error (Appendix~\ref{app:pass1_negative_results}, Table~\ref{tab:pass1_probes}).

\paragraph{Phase 2: Parallel Forward Pass.}
With the incoming latent states $\Sin$ recorded in Phase~1, the Core forward pass has no remaining sequential dependency and runs over all $T$ tokens in parallel like a standard Transformer. Overloading $\corefn$ to denote this full-sequence parallel evaluation (with causal self-attention internal to the Core layers), Phase~2 computes $[Y;\, \Sout] = \corefn(X, \Sin) \in \mathbb{R}^{T \times 2d}$ (where $Y = [y_1, \dots, y_T]$ and $\Sout = [s_1, \dots, s_T]$), followed by the Coda, vocabulary head, and cross-entropy loss $\mathcal{L}$. While \nostate{} runs with standard autograd tracking throughout, both stateful solvers bypass full Core autograd, backpropagate through the loss and Coda to obtain the direct Core output gradients $v_0$, and cache only what Phase~3 needs. \neumannfour{} saves Core layer activations and a weight-free attention-only autograd graph (with detached query, key, and value leaves) so Phase~3a can reuse this single forward pass. \bptt{} runs the Core forward without gradient tracking, caching only the layer inputs, keys ($\mathbf{K}$), values ($\mathbf{V}$), attention outputs ($\mathbf{O}$), and softmax log-sum-exp statistics ($\mathrm{LSE}$) needed to recompute attention in Phase~3b.

\paragraph{Phase 3: State-Gradient Propagation.}
This phase is skipped by \nostate{} and is where \neumannfour{} and \bptt{} primarily differ. Starting from the direct Core output activation gradients $v_0$ (Eq.~\ref{eq:neumann_sum}), each position~$t$ knows how its Coda output $y_t$ directly affected the loss, while the latent-state gradient starts at zero because $s_t$ does not directly enter the loss. However, $s_t$ still influences future token predictions because it is passed into position $t{+}1$, which in turn influences $t{+}2$, and so on. To capture that indirect effect, we propagate output activation gradients back through the Core to obtain gradients with respect to each incoming latent state, and then shift those state gradients one position backward, so position $t{+}1$'s incoming-state gradient is added to position $t$'s outgoing state $s_t$ (Eq.~\ref{eq:neumann_op}). Repeating this backward hop across the entire document yields exact backpropagation through time \citep{werbos1990bptt}. Because documents have finite length~$T$, the sum stops after at most $T{-}1$ hops once gradients reach the document start.

\begin{align}
    \adjop(v) &= \left[\mathbf{0};\; \shiftop^\top\!\left(\left(\frac{\partial \corefn}{\partial \Sin}\right)^{\!\top} v\right)\right] \in \mathbb{R}^{T \times 2d},
    \label{eq:neumann_op} \\
    V^{(W)} &= \sum_{k=0}^{W-1} \adjop^k v_0,
    \qquad v_0 = \left[\frac{\partial \mathcal{L}}{\partial Y};\; \mathbf{0}\right],
    \label{eq:neumann_sum} \\
    \widehat{\nabla}_\theta \mathcal{L} &= \left(\frac{\partial \corefn}{\partial \theta}\right)^{\!\top} V^{(W)},
    \qquad
    \widehat{\nabla}_X \mathcal{L} = \left(\frac{\partial \corefn}{\partial X}\right)^{\!\top} V^{(W)},
    \label{eq:neumann_grads}
\end{align}
where $\shiftop$ shifts carried states one position forward ($\Sin = \shiftop(\Sout)$, zeroed at document starts) and $\shiftop^\top$ is its backward transpose, $\adjop$ applies one backward state-carry hop via a vector-Jacobian product (VJP), and $V^{(W)}$ sums the first $W$ terms of the exact finite Neumann series $V = \sum_{k=0}^{T-1}\adjop^k v_0$ solving the fixed-point equation $V = v_0 + \adjop(V)$ (which terminates cleanly because $\adjop^T = \mathbf{0}$).

\paragraph{Phase 3a: Parallel $W$-Term Neumann Backpropagation (\neumann{}).}
\label{sec:neumann}
Instead of propagating state gradients across all $T$ tokens, \neumann{} stops after $W$ terms, combining truncated BPTT \citep{williams1990tbptt} with truncated Neumann-series backpropagation \citep{liao2018neumannrbp, lorraine2020neumann, geng2021phantom}. In our main runs we set $W{=}4$ (3 state-carry hops), denoted \neumannfour{} (Eq.~\ref{eq:neumann_sum}). Importantly, $W{=}4$ does \emph{not} limit gradients to a 4-token window. When latent state $s_{t-1}$ enters the Core at position~$t$, it modifies the attention keys and values written at position~$t$, and any later token up to our training sequence length $T{=}2{,}048$ can attend to them directly. Each hop therefore counts one step across the carried latent state rather than one token of distance. Within every retained hop, full-document causal attention backpropagation is exact. Beyond Phase~1's FP8-KV quantization, the only approximation in Phase~3a is ignoring indirect feedback paths that cross the carried state more than $W{-}1$ times. Rather than running $W$ separate forward and full backward passes, Phase~3a reuses Phase~2's single forward pass and runs only $W{-}1{=}3$ sequence-parallel backward passes that compute activation gradients ($dX$) and skip all weight-gradient ($dW$) matrix multiplications, accumulating the Core output gradients with constant activation memory in $W$ (Algorithm~\ref{alg:neumann}).

\begin{algorithm}[t]
\caption{Four-Phase Single-Forward $W$-Term Neumann VJP Training Step for the Recurrent Core}
\label{alg:neumann}
\begin{algorithmic}[1]
\Require Prelude outputs $X \in \mathbb{R}^{T \times d}$, document boundary resets, truncation window $W \ge 1$
\Ensure Core outputs $(Y, \Sout)$ and gradients $(\widehat{\nabla}_\theta \mathcal{L},\, \widehat{\nabla}_X \mathcal{L})$
\Statex \textbf{Phase 1: Sequential State Recording} \hfill \textit{// no-grad batched doc decode, FP8 KV cache}
\State $\Sin \gets \mathrm{RecordStatesNoGrad}(X,\; \text{resets})$ \Comment{$\Sin = [s_0, \dots, s_{T-1}]$, reset $s = \mathbf{0}$ at doc starts}
\Statex \textbf{Phase 2: Parallel Forward Pass} \hfill \textit{// all $T$ tokens in parallel}
\State $(Y, \Sout) \gets \corefn(X, \Sin)$ \Comment{save Core activations + attention-only graph}
\State Compute Coda, vocab head, loss $\mathcal{L}$, and direct output gradient $v_0 \gets [\partial \mathcal{L}/\partial Y;\, \mathbf{0}]$
\Statex \textbf{Phase 3a: Parallel $(W{-}1)$-Hop Neumann $dX$ Passes} \hfill \textit{// $(W{-}1)$ input-only hops, zero $dW$ matmuls}
\State $v \gets v_0$, \quad $V \gets v_0$
\For{$k = 1, \dots, W - 1$}
    \State $[g_{\mathrm{in}}^X;\, g_{\mathrm{in}}^{\text{state}}] \gets \mathrm{CoreBackward}_{dX}(v)$ \Comment{input-only VJP; skips all $dW$ matmuls}
    \State $v \gets \big[\mathbf{0};\; \shiftop^\top(g_{\mathrm{in}}^{\text{state}})\big]$ \Comment{shift state-input gradient back 1 token, zero across doc starts}
    \State $V \gets V + v$ \Comment{accumulate $\sum_{j=0}^{k} \adjop^j v_0$}
\EndFor
\Statex \textbf{Phase 4: Final Parallel Backward Pass ($dW$)} \hfill \textit{// single full $dX + dW$ backward pass}
\State $(\widehat{\nabla}_X \mathcal{L},\; \widehat{\nabla}_\theta \mathcal{L}) \gets \mathrm{CoreBackward}_{dX + dW}(V)$ \Comment{computes Eq.~(\ref{eq:neumann_grads}); frees saved activations}
\end{algorithmic}
\end{algorithm}

\paragraph{Phase 3b: Exact Batched Reverse-Time BPTT (\bptt{}).}
\label{sec:reverse_bptt}
To check whether stopping at $W{=}4$ loses quality compared to exact full-document BPTT at 20B-token scale, we also build an exact reference solver. Standard token-by-token PyTorch autograd is far too slow and memory-heavy at $T{=}2{,}048$ because it stores an $O(T)$ activation graph and launches $T$ small single-token backward and weight-gradient passes. Instead, Phase~3b sweeps backward from the last token of each document to the first. By the time the sweep reaches position~$t$, every later token $t' > t$ has already sent back its carried-state gradient (from $t{+}1$) and accumulated its attention gradients into FP32 $dK_t/dV_t$ buffers via a custom race-free Triton reverse-attention kernel, so a single reverse sweep yields the exact total Core output gradient at every position (Appendix Table~\ref{tab:solver_verification}). As in Phase~1, we unpack and batch documents across micro-batches in a length-bucketed CUDA-Graph loop, activating shorter documents only once the reverse sweep reaches their last token while eliminating per-step kernel-launch overhead. We recompute cheap per-token intermediates on the fly from Phase~2's cache and skip all per-token weight gradients ($dW$).

\paragraph{Phase 4: Final Parallel Backward Pass ($dW$).}
Given the total Core output gradients from Phase~3 (either $V^{(W)}$ from Phase~3a or exact gradients from Phase~3b), both \neumannfour{} and \bptt{} end with a single parallel backward pass through the Core, Prelude, and embeddings to compute all remaining weight gradients ($dW$, Eq.~\ref{eq:neumann_grads}), matching \nostate{}'s single $dW$ pass per step. In \neumannfour{}, this pass reuses Phase~2's saved activations and frees them layer by layer, whereas \bptt{} frees its compact Phase~2 cache after Phase~3b and recomputes one differentiable Prelude and Core forward pass right before backpropagation (Figure~\ref{fig:step_timeline}). Both stateful solvers preserve the sequentially recorded forward states without $O(T)$ autograd graphs (Table~\ref{tab:solvers}). Because Phases~1, 2, and~4 have comparable cost across both solvers, their main difference is Phase~3, where \neumannfour{}'s three parallel input-only passes replace \bptt{}'s sequential reverse sweep and make each training step $2.18\times$ faster overall at 35M (Figure~\ref{fig:step_timeline}).

\begin{table}[t]
\centering
\footnotesize
\caption{Comparison of core training regimes on the identical doubled-width \modelname{} architecture ($T{=}2{,}048$, truncation window $W{=}4$). Within every retained feedback hop, full-document causal attention is differentiated exactly, so the regimes differ only in inter-token state forwarding and the number of state-channel backpropagation hops.}
\label{tab:solvers}
\setlength{\tabcolsep}{2.8pt}
\begin{tabular}{@{}lcccccc@{}}
\toprule
\textbf{Regime} & \textbf{State} & \textbf{State Grad} & \textbf{Per-Hop} & \textbf{Core} & \textbf{Core} & \textbf{$dW$} \\
                & \textbf{Carry} & \textbf{Hops}       & \textbf{Attn Scope} & \textbf{Forward} & \textbf{Backward} & \textbf{Passes} \\
\midrule
\nostate{}      & Off ($s{=}\mathbf{0}$) & $0$        & Full ($T$) & $1{\times}$ par.          & $1{\times}$ par.                     & $1$ \\
Naive BPTT      & On                     & Full ($T{-}1$) & Full ($T$) & $T$ seq.                  & $T$ seq.\ (autograd)                 & $T$ \\
\bptt{}         & On                     & Full ($T{-}1$) & Full ($T$) & No-grad rec.\ + $2{\times}$ par. & Rev.\ seq.\ $dX$ + $1{\times}$ par. & $1$ \\
\neumannfour{}  & On                     & $3$ ($W{=}4$) & Full ($T$) & No-grad rec.\ + $1{\times}$ par. & $(W{-}1){\times}$ par.\ $dX$ + $1{\times}$ par. & $1$ \\
\bottomrule
\end{tabular}
\end{table}

\section{Experimental Setup}
\label{sec:setup}

\begin{table}[t]
\centering
\footnotesize
\caption{\modelname{} scaling ladder trained for $20\text{B}$ tokens ($38{,}146$ optimizer steps) across \nostate{}, \neumannfour{}, and \bptt{}. Both scales use head dimension $d_h{=}64$, GQA group size $g{=}4$, $4{\times}$ SwiGLU expansion, sliding window $\Wsw{=}256$, and tied $32\text{k}$ embeddings. The final column reports the fraction of parameters that receive zero gradient when state forwarding is disabled in \nostate{}.}
\label{tab:scaling_ladder}
\setlength{\tabcolsep}{4.8pt}
\begin{tabular}{@{}lccccccc@{}}
\toprule
\textbf{Scale} & \textbf{Total} & \textbf{Non-Emb.} & \textbf{Core} & \textbf{Layers} & \textbf{Width} & \textbf{Heads (KV)} & \textbf{\nostate{}} \\
               & \textbf{Params} & \textbf{Params}   & \textbf{Params} & ($\Lpre/\Lcore/\Lcoda$) & ($d / 2d$) & ($H / 2H$) & \textbf{Zero-Grad} \\
\midrule
35M  & 35.02M  & 26.63M  & 22.82M  & $2 / 6 / 2$ & $256 / 512$  & $4(1) / 8(2)$   & 0.56\% \\
125M & 123.25M & 106.47M & 91.26M  & $2 / 6 / 2$ & $512 / 1024$ & $8(2) / 16(4)$  & 0.64\% \\
\bottomrule
\end{tabular}
\end{table}

We train \nostate{}, \neumannfour{} ($W{=}4$), and exact \bptt{} at both 35M and 125M parameters (Table~\ref{tab:scaling_ladder}). All three regimes share the same \modelname{} architecture, initialization, data order, and random seed ($233$), with \nostate{} disabling only state carry (Section~\ref{sec:architecture}) and \neumannfour{} vs.\ \bptt{} differing only in Phase~3.

All models train on the same 20B-token dataset ($38{,}146$ optimizer steps) split into three stages, with Stage~0 general pretraining (13.2B web, books, code, and science; steps $0$--$25{,}177$, with pure Stage~0 ending at step $22{,}659$), Stage~1 specialized pretraining (6.0B upweighting code, math, and papers; steps $25{,}177$--$36{,}621$, with pure Stage~1 ending at step $35{,}477$), and Stage~2 supervised fine-tuning (SFT, 0.8B across 9 chat, math, and code datasets; steps $36{,}621$--$38{,}146$), linked by smooth 10\% mixture and learning-rate transitions. Each dataset source is independently shuffled before sharding and holding out the 0.1\% validation split (7 of the 9 Stage-2 sources are large enough to retain a validation holdout, Appendix Table~\ref{tab:appendix_dataset}). We apply within- and cross-source Bloom deduplication and strict 13-gram decontamination against all benchmark evaluation splits. All text uses the Llama 32k chat tokenizer \citep{touvron2023llama}.

All runs share the same hyperparameters, with $524{,}288$ tokens per optimizer step, maximum sequence length $2{,}048$, \texttt{bf16-mixed} precision, global gradient clipping at $1.0$, and \texttt{ELLISAdam8bit} (our 8-bit Adam variant combining \texttt{atan2} updates, RMS update clipping, and decoupled weight decay; \citealt{dettmers2022adam8bit, everett2024scaling, loshchilov2019adamw}). The 35M models train on an RTX~4090 (power-capped at $300\text{ W}$) and the 125M models on an RTX~5090. All quality comparisons are plotted against optimizer step number, while iso-hardware runtime and throughput comparisons are benchmarked separately on a single stock-TDP RTX~4090 using uniform $T{=}2{,}048$ sequences (end-to-end 20B training runs pack variable-length documents that are active only over their actual lengths, retiring early in Phase~1 and activating late in Phase~3b, which narrows \bptt{}'s end-to-end overhead relative to the uniform-$T{=}2{,}048$ benchmark).

Validation loss is measured every 256 steps on held-out FineWeb-Edu \citep{penedo2024fineweb} samples during Stages~0--1 (so final pure-Stage-0 and pure-Stage-1 evaluations fall at steps $22{,}528$ and $35{,}328$) and SFT mixture samples during Stage~2. Every 4 steps, we also log two Core diagnostics on an RNG-isolated probe document. State correlation $\rhost$ measures the mean centered pairwise correlation of Core state outputs across positions, while effective state-to-prelude weight ratio $\rstpre$ measures the RMS ratio of state to prelude columns in the first Core layer's combined QKV projection and input $\mathrm{RMSNorm}_1$ map. After training, we evaluate models via \texttt{lm-evaluation-harness} \citep{gao2024evalharness, biderman2024lessons} across 8 standard zero-shot benchmarks (full splits, task-default settings, BOS-prefixed), covering LAMBADA \citep{paperno2016lambada}, PIQA \citep{bisk2020piqa}, ARC-Easy and ARC-Challenge \citep{clark2018arc}, SciQ \citep{welbl2017sciq}, HellaSwag \citep{zellers2019hellaswag}, WinoGrande \citep{sakaguchi2021winogrande}, and MMLU \citep{hendrycks2021mmlu}. Full dataset composition, hyperparameters, and shared optimizations appear in Appendix~\ref{app:setup} (Tables~\ref{tab:appendix_hparams}--\ref{tab:appendix_dataset}).

\section{Results and Analysis}
\label{sec:results}

\begin{table}[t]
\centering
\footnotesize
\caption{Controlled $2{\times}3$ comparison across $35\text{M}$ and $125\text{M}$ \modelname{} models trained for $20\text{B}$ tokens ($38{,}146$ steps). Within each scale, \nostate{}, \neumannfour{}, and \bptt{} share identical parameters, per-token forward FLOPs, and GPU hardware (35M on RTX~4090, 125M on RTX~5090). \textsc{S1} reports held-out FineWeb-Edu validation loss and PPL at the end of pretraining (step $35{,}328$), \textsc{S2} reports final held-out SFT loss (step $38{,}146$), and \textsc{Avg} is the 8-task macro average (Table~\ref{tab:benchmarks}). Best per scale in \textbf{bold}, second-best \underline{underlined}.}
\label{tab:main_results}
\setlength{\tabcolsep}{3.8pt}
\begin{tabular}{@{}llccccccc@{}}
\toprule
\textbf{Scale} & \textbf{Regime} & \textbf{S1 Val} & \textbf{S1 PPL} & \textbf{$\Delta$ S1} & \textbf{S2 Val} & \textbf{8-Task} & \textbf{ktok/s} & \textbf{GPU-h} \\
               &                 & \textbf{(nats)} &                 & \textbf{(nats)}      & \textbf{(nats)} & \textbf{Avg (\%)} &                 &                \\
\midrule
\multirow{3}{*}{35M} & \nostate{} & 3.0857 & 21.88 & $0.0000$ & 1.7295 & \underline{37.90} & 353.2 & 16.6 \\
  & \neumannfour{} & \underline{2.9557} & \underline{19.21} & $-0.1300$ & \underline{1.6076} & 37.32 & 130.5 & 43.8 \\
  & \bptt{} & \textbf{2.9532} & \textbf{19.17} & $-0.1325$ & \textbf{1.6058} & \textbf{38.65} & 69.4 & 81.1 \\
\midrule
\multirow{3}{*}{125M} & \nostate{} & 2.7362 & 15.43 & $0.0000$ & 1.3869 & 41.21 & 193.6 & 29.4 \\
  & \neumannfour{} & \textbf{2.6244} & \textbf{13.80} & $-0.1118$ & \textbf{1.2851} & \underline{42.26} & 81.2 & 70.6 \\
  & \bptt{} & \underline{2.6251} & \underline{13.81} & $-0.1111$ & \underline{1.2868} & \textbf{42.49} & 48.3 & 116.4 \\
\bottomrule
\end{tabular}
\end{table}

\begin{table}[t]
\centering
\scriptsize
\caption{Zero-shot downstream benchmark accuracy (\%) via \texttt{lm-eval} across all six trained models ($20\text{B}$ tokens). Metrics follow standard \texttt{lm-eval} conventions (\texttt{acc\_norm} on PIQA, ARC-E, SciQ, HellaSwag, and ARC-C, and \texttt{acc} on LAMBADA, WinoGrande, and MMLU). All training data are decontaminated against these evaluation splits (Appendix~\ref{app:setup}). Best per scale in \textbf{bold}, second-best \underline{underlined}.}
\label{tab:benchmarks}
\setlength{\tabcolsep}{3.0pt}
\begin{tabular}{@{}llccccccccc@{}}
\toprule
\textbf{Scale} & \textbf{Regime} & \textbf{LAMB.} & \textbf{PIQA} & \textbf{ARC-E} & \textbf{SciQ} & \textbf{Hella.} & \textbf{WinoG.} & \textbf{ARC-C} & \textbf{MMLU} & \textbf{Avg} \\
\midrule
\multirow{3}{*}{35M} & \nostate{} & 17.85 & 55.50 & \textbf{37.92} & \textbf{67.00} & 28.17 & \underline{50.28} & \underline{22.10} & \underline{24.41} & \underline{37.90} \\
  & \neumannfour{} & \underline{20.18} & \underline{55.93} & 36.41 & 61.60 & \underline{29.12} & 49.25 & 21.84 & 24.24 & 37.32 \\
  & \bptt{} & \textbf{21.87} & \textbf{57.18} & \underline{37.54} & \underline{64.50} & \textbf{29.38} & \textbf{51.30} & \textbf{22.44} & \textbf{24.95} & \textbf{38.65} \\
\midrule
\multirow{3}{*}{125M} & \nostate{} & 24.92 & 60.28 & \textbf{43.81} & 69.50 & 31.52 & 51.22 & 24.32 & \underline{24.12} & 41.21 \\
  & \neumannfour{} & \underline{28.70} & \textbf{61.81} & \underline{42.17} & \underline{70.30} & \underline{33.61} & \underline{51.93} & \textbf{25.85} & 23.69 & \underline{42.26} \\
  & \bptt{} & \textbf{30.76} & \underline{61.70} & 39.94 & \textbf{70.90} & \textbf{34.16} & \textbf{52.49} & \underline{25.51} & \textbf{24.49} & \textbf{42.49} \\
\bottomrule
\end{tabular}
\end{table}

\begin{figure}[t]
\centering
\includegraphics[width=\linewidth]{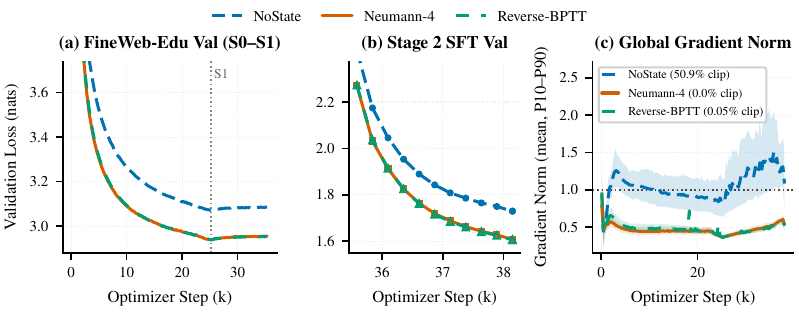}
\caption{Held-out validation loss curves (Panels~a--b) and binned mean global gradient norms with 10th--90th percentile variation bands and post-warmup clip rates (Panel~c) for \nostate{}, \neumannfour{}, and \bptt{} at $35\text{M}$ plotted against optimizer step ($524{,}288$ tokens/step).}
\label{fig:curves}
\end{figure}

\begin{figure}[t]
\centering
\includegraphics[width=\linewidth]{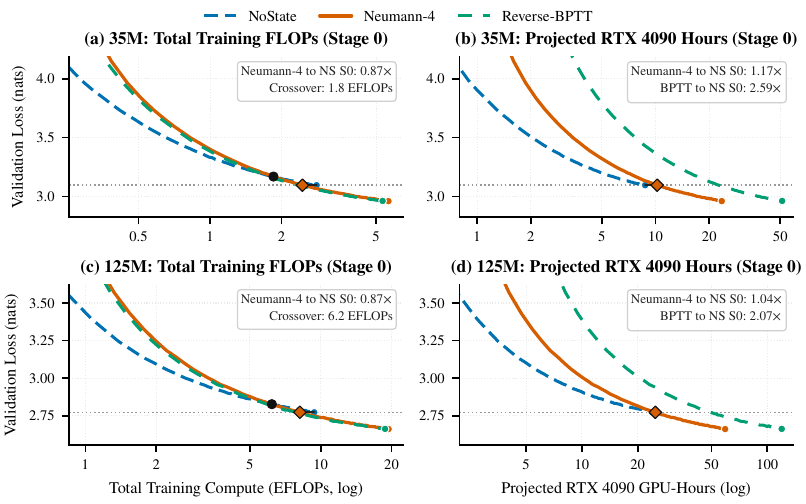}
\caption{Stage-0 held-out FineWeb-Edu validation loss (post-warmup constant learning rate $3{\times}10^{-4}$ and fixed mixture, steps $\le 22{,}528$) plotted against analytic total training compute (left, Appendix Table~\ref{tab:solver_verification}c) and projected single-RTX-4090 GPU-hours (right, $\text{step} \times \text{step time}$ from Table~\ref{tab:rtx4090_timings}a) at $35\text{M}$ and $125\text{M}$ parameters. Validation loss is measured every 256 steps and linearly interpolated. Dotted horizontal lines mark \nostate{}'s Stage-0 end loss (step $22{,}528$). Diamonds mark where \neumannfour{} matches it, and black circles mark FLOP crossovers.}
\label{fig:wallclock_crossover}
\end{figure}

\subsection{Does Deep Inter-Token State Propagation Help?}
\label{sec:results_recurrence}

\begin{figure}[t]
\centering
\includegraphics[width=\linewidth]{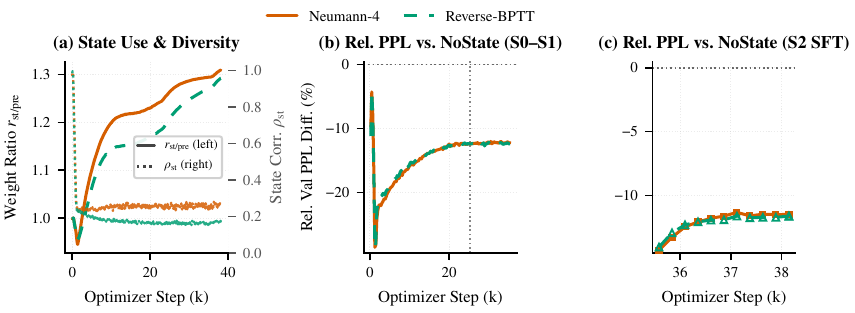}
\caption{Diagnostics inside the doubled-width Core at $35\text{M}$ (Section~\ref{sec:results_solver}). Panel~a tracks effective state-to-prelude input weight ratio $\rstpre$ and state correlation $\rhost$. Panels~b and~c plot the relative validation perplexity difference compared to \nostate{} for \neumannfour{} ($W{=}4$) and exact \bptt{} during pretraining (Stages~0--1) and instruction tuning (Stage~2 SFT).}
\label{fig:diagnostics}
\end{figure}

\paragraph{Validation Loss and Perplexity.}
At 35M parameters, enabling inter-token state carry lowers held-out FineWeb-Edu Stage-1 validation loss by $0.1300$ nats ($-12.2\%$ PPL) for \neumannfour{} and $0.1325$ nats ($-12.4\%$ PPL) for \bptt{} (Table~\ref{tab:main_results}, Figure~\ref{fig:curves}a--b, and Figure~\ref{fig:diagnostics}b--c). Both stateful models carry this advantage through Stage-2 instruction tuning, outperforming \nostate{} on all 7 validation sources. At 125M parameters, \neumannfour{} and \bptt{} closely track each other, lowering Stage-1 loss by $0.1118$ and $0.1111$ nats ($-10.6\%$ and $-10.5\%$ PPL) and Stage-2 loss by $0.1017$ and $0.1001$ nats ($-9.7\%$ and $-9.5\%$ PPL), again winning all 7 Stage-2 sources.

\paragraph{Downstream Benchmarks.}
Across the 8 zero-shot tasks in Table~\ref{tab:benchmarks}, several multiple-choice benchmarks sit near random chance at these scales (such as MMLU and WinoGrande), and 35M \neumannfour{} trails \nostate{} slightly on the 35M macro average (due to lower SciQ and ARC-E scores). At 125M, both \neumannfour{} ($+1.05$~pp, winning 6/8 tasks) and \bptt{} ($+1.28$~pp, winning 7/8 tasks) outperform \nostate{}. On the largest continuation benchmarks, LAMBADA and HellaSwag, both stateful regimes show a consistent advantage across scales, led by \bptt{} ($+5.84$~pp on 125M LAMBADA and $+2.64$~pp on HellaSwag). Enabling state carry at 125M parameters requires no extra decode FLOPs, yet adds a gain equivalent to $32\%$ of the full $3.5\times$ scaling jump from 35M to 125M \nostate{} on Stage-1 loss, $32\%$--$39\%$ on 8-task macro accuracy, and $53\%$--$83\%$ on LAMBADA and HellaSwag.

\paragraph{Token and Compute Efficiency.}
In pure Stage~0 (constant learning rate and fixed mixture, Figure~\ref{fig:wallclock_crossover}), \neumannfour{} matches \nostate{}'s Stage-0 end loss in $2.30\times$ fewer tokens at 35M and $2.38\times$ fewer tokens at 125M. Because each \neumannfour{} step requires only $2.01\times$ (35M) to $2.07\times$ (125M) the training FLOPs of \nostate{} (Appendix Table~\ref{tab:solver_verification}c), reaching the same Stage-0 loss takes $13\%$ fewer total training FLOPs ($0.87\times$) at both scales, crossing below \nostate{} well before Stage~0 ends (Figure~\ref{fig:wallclock_crossover}a,c). Because sequential Phase~1 is memory-bandwidth-bound rather than compute-bound, projected RTX~4090 step times (Table~\ref{tab:rtx4090_timings}a) carry extra overhead beyond the FLOP ratio, so matching \nostate{}'s Stage-0 loss takes $1.17\times$ projected RTX~4090 hours at 35M and narrows to $1.04\times$ at 125M as wider Core layers better utilize the GPU (Figure~\ref{fig:wallclock_crossover}b,d). On the 125M RTX~5090 training runs ($2.38\times$ step ratio), it reaches $1.00\times$ wall-clock break-even inside Stage~0. Whereas \citet{tirosh2026lift} (LIFT) report that none of the teacher-free self-generated-state variants they tested beat a compute-matched Transformer, our results show that backpropagating gradients through the carried state lets \modelname{} learn effective latent states on its own and match or beat \nostate{} at matched compute.

\begin{table}[t]
\centering
\scriptsize
\caption{Iso-hardware single-RTX~4090 ($24\text{ GiB}$, stock TDP, \texttt{bf16-mixed}, \texttt{torch.compile}) training and inference benchmark on uniform $T{=}2{,}048$ sequences across $35\text{M}$ and $125\text{M}$ parameters. \textbf{(a)}~Per-step ($524{,}288$ tokens, \texttt{ELLISAdam8bit}, auto-fitted chunk size) phase breakdown, throughput, step-time ratio vs.\ \nostate{}, speedup vs.\ \bptt{}, and peak allocated VRAM. Fwd+Bwd combines Phases~2--4 for \neumann{} and reports Phase~4 only for \bptt{}. \textbf{(b)}~Batch-1 prompt prefill latency (\nostate{}, exact sequential \modelname{}, parallel \texttt{Picard-12} \modelname{}), CUDA-Graph 1-token KV decode parity, and isolated prefill peak allocated VRAM at $T{=}2{,}048$. Bold highlights \neumannfour{}'s speedup over \bptt{} in (a) and \texttt{Picard-12} over exact sequential prefill in (b).}
\label{tab:rtx4090_timings}

\textbf{(a) Training Step Breakdown ($T{=}2{,}048$, $524{,}288$ tok/step, Single RTX~4090)}\\[2pt]
\setlength{\tabcolsep}{3.0pt}
\begin{tabular}{@{}llrrrrrrrr@{}}
\toprule
\textbf{Scale} & \textbf{Regime} & \textbf{P1 (s)} & \textbf{P2+3 (s)} & \textbf{Fwd+Bwd} & \textbf{Step (s)} & \textbf{ktok/s} & \textbf{vs.\ NS} & \textbf{vs.\ BPTT} & \textbf{VRAM (GiB)} \\
\midrule
\multirow{6}{*}{35M} & \nostate{} & -- & -- & 1.39 & 1.40 & 374.9 & $1.00\times$ & $5.85\times$ & 3.32 \\
  & Neumann ($W{=}1$) & 1.09 & -- & 1.41 & 2.51 & 208.9 & $1.80\times$ & $3.26\times$ & 3.82 \\
  & Neumann ($W{=}2$) & 1.09 & -- & 1.86 & 2.96 & 177.3 & $2.12\times$ & $2.77\times$ & 3.55 \\
  & Neumann ($W{=}3$) & 1.10 & -- & 2.26 & 3.36 & 156.0 & $2.40\times$ & $2.43\times$ & 3.55 \\
  & \neumannfour{} & 1.10 & -- & 2.66 & 3.76 & 139.6 & $2.69\times$ & \textbf{2.18$\times$} & 3.55 \\
  & \bptt{} & 1.10 & 6.05 & 1.03 & 8.18 & 64.1 & $5.85\times$ & $1.00\times$ & 11.70 \\
\midrule
\multirow{3}{*}{125M} & \nostate{} & -- & -- & 3.82 & 3.83 & 136.9 & $1.00\times$ & $5.00\times$ & 6.76 \\
  & \neumannfour{} & 2.18 & -- & 7.28 & 9.47 & 55.4 & $2.47\times$ & \textbf{2.02$\times$} & 7.33 \\
  & \bptt{} & 2.66 & 13.33 & 3.14 & 19.13 & 27.4 & $5.00\times$ & $1.00\times$ & 15.17 \\
\bottomrule
\end{tabular}

\vspace{6pt}
\textbf{(b) Inference Prefill, CUDA-Graph 1-Token Decode \& Peak VRAM ($B{=}1$, $T{=}2{,}048$, Single RTX~4090)}\\[2pt]
\setlength{\tabcolsep}{3.6pt}
\begin{tabular}{@{}lrrrrcc@{}}
\toprule
\textbf{Scale} & \textbf{NoState (ms)} & \textbf{Exact (ms)} & \textbf{Picard-12 (ms)} & \textbf{P12 vs.\ Ex} & \textbf{CG Decode (NS / DLSP, ms)} & \textbf{VRAM (NS / Ex / P12, GiB)} \\
\midrule
35M & 4.42 & 323.2 & \textbf{16.00} & \textbf{20.2$\times$} & 0.81 / 0.81 & 0.24 / 0.22 / 0.24 \\
125M & 6.68 & 657.2 & \textbf{41.79} & \textbf{15.7$\times$} & 0.83 / 0.84 & 0.76 / 0.72 / 0.76 \\
\bottomrule
\end{tabular}
\end{table}

\subsection{\texorpdfstring{$W$}{W}-Term Neumann VJP vs.\ Exact Reverse-Time BPTT and Window Ablation}
\label{sec:results_solver}

\paragraph{\neumannfour{} vs.\ Exact \bptt{}.}
Stopping state-gradient propagation after $W{=}4$ terms (3 state-carry hops) gives up almost none of exact full-document \bptt{}'s validation gain while cutting training cost sharply (Tables~\ref{tab:main_results} and~\ref{tab:rtx4090_timings}a, Figure~\ref{fig:diagnostics}b--c). At 35M, \neumannfour{} recovers $98.1\%$ of \bptt{}'s Stage-1 loss gain and $98.5\%$ of its Stage-2 SFT gain. At 125M, \neumannfour{} slightly edges \bptt{} on both Stage-1 and Stage-2 validation loss, while \bptt{} keeps a small downstream advantage, most notably on LAMBADA at both scales, where full-document credit assignment may help long-range final-word prediction. On a single RTX~4090, \neumannfour{} runs $2.18\times$ faster per step than \bptt{} with $3.3\times$ less peak VRAM at 35M, and $2.02\times$ faster with $2.1\times$ less VRAM at 125M (corresponding to $1.68\times$--$1.88\times$ higher steady throughput and $1.65\times$--$1.85\times$ fewer GPU-hours end-to-end on packed 20B runs, Table~\ref{tab:main_results}). Numerical solver checks on the trained 35M checkpoint (evaluated on synthetic random packed token sequences) are detailed in Appendix~\ref{app:solver_verification}, Table~\ref{tab:solver_verification}a--b (with real FineWeb-Edu validation checks for FP8-KV in Appendix Table~\ref{tab:pass1_probes}). \bptt{} matches naive sequential autograd at $T{=}64$ ($1.000000$ cosine in FP32 and $0.9992$ in BF16), while \neumannfour{} reaches $0.9849$ cosine ($0.9831$ with FP8-KV) compared to $0.7362$ for detached $W{=}1$. Dynamic FP8~E4M3 KV recording at $T{=}2{,}048$ introduces only $2.0\%$ state relative $\ell_2$ error and $0.99985$ \neumannfour{} gradient cosine on synthetic sequences ($1.67\%$ state error and $0.9996$ Core gradient cosine on real FineWeb-Edu documents) while cutting KV memory to $0.531\times$ and speeding up Phase~1 by $1.10\times$.

\paragraph{Neumann Window ($W$) Ablation.}
To isolate how many backward state hops are needed, we train 35M models across $W \in \{0, 1, 2, 3, 4, \infty\}$ up to $5.1\text{B}$ tokens (Table~\ref{tab:w_ablation}). Detached stop-gradient replay ($W{=}1$, analogous to the detached self-generated-state regime in LIFT; \citealt{tirosh2026lift}) captures only $25.4\%$ of \neumannfour{}'s loss gain, produces highly correlated low-diversity states ($\rhost{=}0.928$), weakens state weighting ($\rstpre{=}0.611$), and clips $23.9\%$ of steps (gradient norm above $1.0$). Adding a single backward state-carry hop ($W{=}2$) leads to $95.9\%$ of the full gain, drops clipping to $0.0\%$, and restores healthy state diversity ($\rhost{=}0.296$, $\rstpre{=}1.129$) at $2.12\times$ \nostate{} step time (Table~\ref{tab:rtx4090_timings}a). Windows $W{=}3$ ($99.1\%$) and $W{=}4$ saturate right alongside exact \bptt{} ($98.1\%$).

\paragraph{State Utilization and Optimization Stability.}
Across full 20B-token runs, both \neumannfour{} and \bptt{} sustain active, non-collapsed state channels (Figure~\ref{fig:diagnostics}a). State correlation $\rhost$ briefly spikes close to $1.0$ early during warmup, but recovers rapidly and stabilizes before warmup ends, finishing around $0.28$--$0.31$ for \neumannfour{} and $0.19$ for \bptt{} at both scales. Incoming state weights reach $\rstpre$ values of $1.31$ and $1.29$ at 35M ($1.19$ and $1.32$ at 125M). At 35M, \nostate{} clips $50.9\%$ of post-warmup steps with elevated gradient norms, whereas \neumannfour{} ($0.0\%$) and \bptt{} ($0.05\%$) virtually eliminate clipping (Figure~\ref{fig:curves}c). At 125M, \nostate{} clipping drops to $0.23\%$ (vs.\ $0.01\%$ for \neumannfour{} and $0.03\%$ for \bptt{}).

\begin{table}[t]
\centering
\footnotesize
\caption{Neumann truncation window ($W$) ablation at $35\text{M}$ parameters on identical Stage-0 data (\texttt{seed=233}, evaluated at step $9{,}728$, $\approx 5.1\text{B}$ tokens). Detached stop-gradient replay ($W{=}1$) captures only $25.4\%$ of the full gain with high state correlation ($\rhost$) and frequent clipping. A sharp jump occurs at $W{=}2$ ($95.9\%$), and $W \in \{3, 4\}$ match exact \bptt{} ($W{=}\infty$).}
\label{tab:w_ablation}
\setlength{\tabcolsep}{4.5pt}
\begin{tabular}{@{}clcccccc@{}}
\toprule
$W$ & \textbf{Regime} & \textbf{Val @ 5.1B} & \textbf{$\Delta$ vs.\ NS} & \textbf{\% of $W{=}4$} & \textbf{$\rhost$} & \textbf{$\rstpre$} & \textbf{Clip (\%)} \\
\midrule
$0$ & NoState & 3.2734 & $0.0000$ & 0.0\% & -- & -- & 64.5 \\
$1$ & Neumann ($W{=}1$) & 3.2284 & $-0.0450$ & 25.4\% & 0.928 & 0.611 & 23.9 \\
$2$ & Neumann ($W{=}2$) & 3.1036 & $-0.1698$ & 95.9\% & 0.296 & 1.129 & 0.0 \\
$3$ & Neumann ($W{=}3$) & \underline{3.0979} & $-0.1755$ & 99.1\% & 0.324 & 1.156 & 0.0 \\
$4$ & \neumannfour{} & \textbf{3.0963} & $-0.1772$ & 100.0\% & 0.247 & 1.195 & 0.0 \\
$\infty$ & \bptt{} & 3.0996 & $-0.1739$ & 98.1\% & 0.177 & 1.142 & 0.0 \\
\bottomrule
\end{tabular}
\end{table}

\subsection{Systems Efficiency and Parallel Picard Prefill}
\label{sec:results_systems}

\paragraph{Iso-Hardware Training Scaling.}
Per-token model-forward FLOPs are identical across regimes, while total training-solver FLOPs are $2.01\times$--$2.07\times$ for \neumannfour{} and $1.90\times$--$2.00\times$ for \bptt{} (Appendix Table~\ref{tab:solver_verification}c). On a single RTX~4090 (Table~\ref{tab:rtx4090_timings}a), \neumannfour{}'s per-step overhead relative to \nostate{} shrinks from $2.69\times$ at 35M to $2.47\times$ at 125M because wider $2d$ Core matrix multiplications better amortize sequential recording, dropping Phase~1 from $29.2\%$ to $23.0\%$ of step time. Peak VRAM for \neumannfour{} stays within $+7\%$--$8\%$ of \nostate{} at both scales, whereas \bptt{} uses $2.2\times$--$3.5\times$ as much memory for its Phase-2 cache and FP32 reverse-attention buffers. Across longer contexts (Appendix~\ref{app:context_scaling}, Figure~\ref{fig:context_scaling}, Table~\ref{tab:context_scaling}), batched exact Phase~1 stays practical through $T \le 8\text{K}$, while at $T \ge 16\text{K}$ its linear sequential cost dominates.

\paragraph{Inference Decode Parity and Prefill Bottleneck.}
Under CUDA-Graph single-token KV-cached decoding (batch size $B{=}1$, $T{=}2{,}048$, single RTX~4090, Table~\ref{tab:rtx4090_timings}b), \modelname{} matches \nostate{} at $0.81\,\text{ms/tok}$ ($1.00\times$) at 35M and $0.84\,\text{ms/tok}$ ($1.01\times$) at 125M. Exact sequential prompt prefill is the main inference bottleneck, taking $323.2\,\text{ms}$ ($73\times$ slower than \nostate{}) at 35M and $657.2\,\text{ms}$ ($98\times$ slower) at 125M.

\paragraph{Zero-Retraining Parallel Picard Prefill.}
Running parallel Picard iteration on trained weights without retraining closes most of this $B{=}1$ prefill gap. At $T{=}2{,}048$ (Table~\ref{tab:rtx4090_timings}b), \texttt{Picard-12} speeds up prefill by $15.7\times$--$20.2\times$ over exact sequential execution at matched VRAM, cutting the remaining gap to \nostate{} to $3.6\times$--$6.3\times$. Perplexity error roughly halves per pass and is virtually lossless by $K{=}12$ parallel passes on both LAMBADA and $T{=}2{,}048$ FineWeb-Edu ($\le 0.31\%$ overall and $\le 0.59\%$ late-half PPL increase, Appendix Table~\ref{tab:picard_prefill}, Figure~\ref{fig:picard_convergence}), though Picard diverges on freshly initialized weights and is therefore restricted to post-training prefill (Appendix Table~\ref{tab:pass1_probes}). Under batched serving, \texttt{Picard-12} remains faster through $B \le 16$, while exact batched sequential prefill overtakes at $B{=}32$ (125M) with lower VRAM, supporting a simple hybrid rule that uses \texttt{Picard-12} for $B \le 16$ and exact sequential prefill for $B \ge 32$ (Appendix Table~\ref{tab:picard_timings}b, Figure~\ref{fig:picard_timings}).

\section{Related Work}
\label{sec:related_work}

\paragraph{Recurrent-Depth and Looped Transformers.}
These models repeat shared layers \emph{vertically} across depth to refine token representations, from Universal Transformers \citep{dehghani2019universal} and looped-Transformer reasoning analyses \citep{saunshi2025reasoning} to scaled recurrent-depth language models \citep{geiping2025scaling, bae2025mor, zhu2025ouro}. They spend multiple sequential passes (or adaptive depth) per token, whereas during decoding, \modelname{} runs each Core layer once per token and carries its latent state \emph{horizontally} across tokens at matched FLOPs relative to \nostate{}.

\paragraph{Recurrent-Memory, State-Space, and Latent-Thought Models.}
Segment-memory Transformers pass cached hidden states or extra memory tokens across chunks \citep{dai2019transformerxl, bulatov2022rmt}, while Block-Recurrent Transformers \citep{hutchins2022blockrecurrent} maintain a block-level state via a gated cross-attention cell. Linear RNNs, state-space models \citep{peng2023rwkv, gu2024mamba, dao2024mamba2}, and their attention hybrids \citep{de2024griffin, lieber2025jamba} update per-layer linear recurrences in place of, or interleaved with, self-attention. Adjacent latent-reasoning methods add auxiliary next-hidden-state losses without recurrent inference \citep{teoh2025nextlat} or run extra continuous-thought forward steps before answering \citep{hao2025coconut}. In contrast, \modelname{} retains causal self-attention without extra memory tokens or thought steps, updating one unconstrained $d$-dimensional state jointly with the token stream inside a multi-layer Core.

\paragraph{Token-Recurrent Latent-Feedback Transformers.}
Building on Feedback Transformers \citep{fan2021feedback}, which attend sequentially over pooled cross-layer states, several recent token-recurrent Transformers inject previous-token states at fixed width~$d$. Latent Recurrent Transformers \citep{huang2026lrt} add a prior intermediate activation via gated KV projections and a residual link, while T\textsuperscript{2}MLR \citep{cai2026t2mlr} feeds an accumulated middle-layer state back into an earlier layer via gated fusion. Full-Bandwidth Transformers \citep{wang2026fullbandwidth} multiplicatively gate the top-layer state using the input embedding, and Turbo Connection \citep{tang2026turboconnection} adds dense downward low-rank residual connections between layers. Among designs with separate structured states, LIFT \citep{tirosh2026lift} propagates embedded top-$k$ next-token distributions, while Latent Lattice LMs \citep{duggal2026latentlattice} use per-layer affine recurrences (plus an optional nonlinear top-to-bottom refiner) to modulate each block's attention and MLP. Instead, \modelname{} concatenates an unconstrained state into dedicated channels inside a $2d$ Core of standard blocks, without custom gates or structured states.

\paragraph{Scalable Training and Parallel Solvers for Nonlinear Recurrence.}
Our backward solver builds on exact and truncated BPTT \citep{werbos1990bptt, williams1990tbptt}, implicit differentiation \citep{bai2019deq}, and truncated Neumann-series or phantom gradients \citep{liao2018neumannrbp, geng2021phantom}. Unlike infinite-depth equilibrium solvers that require a contraction assumption, our finite-length series terminates after at most $T{-}1$ hops. Picard/Jacobi \citep{song2021parallel, shih2023parallel} and Newton solvers \citep{danieli2023deeppcr, lim2024deer, danieli2026pararnn} parallelize nonlinear recurrences, though these parallel Newton solvers rely on Markovian transitions where each step depends only on the previous state, whereas dense causal attention couples every token to all earlier ones (Appendix~\ref{app:pass1_negative_results}). Most recent token-recurrent pretraining avoids sequential BPTT via approximate forward rollouts such as multi-pass Jacobi \citep{cai2026t2mlr, wang2026fullbandwidth}, interleaved updates \citep{huang2026lrt}, or teacher-forced state supervision \citep{tirosh2026lift}. T\textsuperscript{2}MLR \citep{cai2026t2mlr} also truncates backward recurrence to $4$ steps and includes a $1\text{B}$-token exact-forward control (Appendix~B.4) showing Jacobi training matches exact sequential forward under that truncation, while treating exact full-document $T{=}2{,}048$ BPTT as intractable. Turbo Connection \citep{tang2026turboconnection} instead runs exact group autograd on short fine-tuning sequences. Because approximate rollouts can lose quality \citep{huang2026lrt}, introduce train--inference mismatch (as in the nonlinear refiner of \citealt{duggal2026latentlattice}), or require external teachers, we reuse a single sequentially recorded forward pass, truncate backward state gradients to $W$ Neumann terms ($W{-}1$ parallel hops) with an explicit $W$-window sweep, and benchmark against exact batched full-document \bptt{} at $T{=}2{,}048$ across $20\text{B}$ tokens. Like prior parallel-prefill methods \citep{cai2026t2mlr, wang2026fullbandwidth, huang2026lrt, tirosh2026lift}, we accelerate inference prefill with parallel passes, while restricting Picard iteration to post-training prefill to avoid step-0 divergence (Appendices~\ref{app:pass1_negative_results} and~\ref{app:context_scaling}).

\section{Risks}
\label{sec:risks}

In standard autoregressive Transformers, multi-step reasoning across tokens relies primarily on discrete token outputs (e.g., chain-of-thought; \citealt{wei2022cot}), which external systems can monitor for safety \citep{korbak2025monitorability}, even though verbalized chain-of-thought faithfulness is already imperfect \citep{turpin2023unfaithful, lanham2023faithfulness}.
In a model that uses \modelname{}, latent reasoning can become more detached from the output tokens. While we do not observe deceptive behavior at our $35\text{M}$--$125\text{M}$ scales, as this architecture is scaled up, latent state propagation may become more robust and independent of intermediate reasoning outputs, especially during reinforcement learning (RL) with sparse reward signals. This could make token-level alignment training and safety monitoring systems insufficient to reliably detect or prevent misalignment and covert scheming \citep{meinke2024scheming}.
This issue could be mitigated through:
\begin{itemize}
    \item Decoding and analyzing the carried state $s_t$
    \item Regularization or auxiliary objectives encouraging state-to-token transparency during RL post-training
\end{itemize}

We strongly recommend developing reliable methods for state or activation monitoring \emph{before} training a \modelname{} model at frontier scale.

\section{Limitations and Conclusion}
\label{sec:conclusion}

\paragraph{Limitations and Future Work.}
Our evaluation covers $35\text{M}$ and $125\text{M}$ parameters trained for $20\text{B}$ tokens with a single random seed ($233$) per run due to compute constraints. At these scales, several multiple-choice benchmarks (such as MMLU and WinoGrande) remain near random chance, so testing larger parameter scales, longer token budgets, and multi-seed variance remains future work.

A central engineering limitation is the sequential Phase~1 state recording. Because Phase~1 is memory-bandwidth-bound, \neumannfour{} still takes $2.47\times$--$2.69\times$ longer per optimizer step than \nostate{} on an RTX~4090 despite using only $2.01\times$--$2.07\times$ more training FLOPs (Table~\ref{tab:rtx4090_timings}a, Appendix Table~\ref{tab:solver_verification}c). Its sequential cost also grows linearly with sequence length and dominates training time at $T \ge 16\text{K}$ (Appendix~\ref{app:context_scaling}). At inference, exact single-prompt prefill is $73\times$--$98\times$ slower than \nostate{} at $T{=}2{,}048$. Zero-retraining \texttt{Picard-12} removes most of this bottleneck, but single-prompt prefill still remains $3.6\times$--$6.3\times$ slower than \nostate{} (Table~\ref{tab:rtx4090_timings}b). Because plain Picard iteration diverges on freshly initialized weights (Appendix Table~\ref{tab:pass1_probes}), it cannot replace Phase~1 from step~0. A promising untested direction for future work is two-phase context extension, where a model pretrains at $T{=}2{,}048$ with exact sequential Phase~1 until state propagation stabilizes and then switches Phase~1 to zero-KV parallel Picard ($K{=}12$--$16$) during long-context continued pretraining at $T \ge 16\text{K}$.

Truncating backward state gradients at $W{=}4$ also leaves a small long-range gap. While \neumannfour{} matches or slightly beats exact \bptt{} on Stage-1 and Stage-2 validation loss, exact \bptt{} still achieves $+1.69$ to $+2.06$~pp higher accuracy on LAMBADA across both scales and settles at lower state correlation ($\rhost{=}0.19$ vs.\ $0.28$--$0.31$). Testing a hybrid schedule that trains Stages~0--1 with cheaper \neumannfour{} and switches to exact \bptt{} only during Stage-2 instruction tuning and its Stage-1$\to$2 transition (the final $7\%$ of steps) could reveal whether a brief exact-BPTT phase recovers this long-range edge at minimal extra cost. Finally, beyond computational trade-offs, carrying continuous states outside the visible token stream introduces alignment-monitoring risks that should be addressed before frontier-scale deployment (Section~\ref{sec:risks}).

\paragraph{Conclusion.}
We introduced Deep Latent State Propagation (\modelname{}), a doubled-width Prelude--Core--Coda Transformer that hands a continuous $d$-dimensional latent state from near the top of one token directly to near the bottom of the next. Pairing no-grad FP8-KV state recording with a parallel $W$-term Neumann backward solver (\neumannfour{}) makes this deep recurrence practical to train and directly comparable against an exact batched $T{=}2{,}048$ \bptt{} reference. Across controlled $35\text{M}$ and $125\text{M}$ runs, \modelname{} offers clear advantages over a stateless baseline. It lowers held-out pretraining perplexity by $10.5\%$--$12.4\%$, carries those gains across all 7 held-out instruction-tuning sources and continuation benchmarks, requires $13\%$ fewer training FLOPs to match \nostate{}'s Stage-0 loss while reaching wall-clock parity at $125\text{M}$ on RTX~5090 runs ($1.04\times$ projected on RTX~4090), matches exact \bptt{}'s validation loss at over $2\times$ the full-context step speed ($1.7\times$--$1.9\times$ end-to-end) and less than half the peak memory, and preserves single-token CUDA-Graph decode speed. These gains come with concrete disadvantages, namely higher per-step training latency, slower prompt prefill, linear sequential recording cost at long training contexts, and a small remaining LAMBADA advantage for exact \bptt{}. Taken together, \modelname{} trained with \neumannfour{} provides a simple and competitive trade-off for token-limited training and decode-heavy inference at standard context lengths.

\bibliographystyle{plainnat}
\bibliography{references}

\clearpage
\appendix
\section{Complete Training Hyperparameters, Shared Optimizations, and Dataset Mixture}
\label{app:setup}

\begin{table}[htbp]
\centering
\footnotesize
\caption{Shared optimization, training, and evaluation hyperparameters across all six $20\text{B}$-token runs ($35\text{M}$ and $125\text{M}$ across \nostate{}, \neumannfour{}, and \bptt{}).}
\label{tab:appendix_hparams}
\setlength{\tabcolsep}{6pt}
\begin{tabular}{@{}p{0.32\textwidth}p{0.64\textwidth}@{}}
\toprule
\textbf{Hyperparameter} & \textbf{Value} \\
\midrule
Total training tokens / steps & $20.0\text{B}$ tokens ($38{,}146$ optimizer steps) \\
Global batch size & $524{,}288$ tokens/step ($32 \times 16{,}384$ packed micro-batches) \\
Max training sequence length $T$ & $2{,}048$ tokens (packed end-to-end, doc-masked) \\
Tokenizer & Llama 32k chat (\texttt{vocab\_size}$=32{,}002$, padded $32{,}768$) \citep{touvron2023llama} \\
Optimizer & \texttt{ELLISAdam8bit} ($\beta_1{=}0.9$, $\beta_2{=}0.95$, \texttt{atan2}, RMS update clip) \citep{dettmers2022adam8bit,everett2024scaling} \\
Weight decay & $4{\times}10^{-5}$ decoupled (ref.\ $\mathrm{lr}_{\mathrm{ref}}{=}10^{-4}$, eff.\ AdamW $\lambda{=}0.4$; $0$ on biases/norms; Appendix~\ref{app:setup}) \citep{loshchilov2019adamw} \\
LR schedule & Trapezoid: base LRs $[3{\times}10^{-4},\, 1{\times}10^{-4},\, 5{\times}10^{-5}]$ across Stages 0/1/2 \\
Warmup / cooldown / min LR & $1{,}024$ warmup steps / $256$ cooldown steps / $\text{min\_lr}=0$ \\
Gradient clipping & Global $L_2$ norm $1.0$ \\
Precision & \texttt{bf16-mixed} (Core residual stream in BF16, Prelude/Coda in FP32); FP8 E4M3 KV recording; FP32 $d\mathbf{K}/d\mathbf{V}$ in \bptt{} \\
Loss objective & Exact per-supervised-token cross-entropy (assistant tokens only in Stage 2 SFT) \\
Initialization & Truncated-normal Takase ($\pm 3\sigma$, non-orthogonal) \citep{takase2025spike} \\
Random seed & $233$ (identical initialization and data order across regimes) \\
Validation cadence & Every $256$ steps ($16 \times 16 = 256$ padded rows per eval) \\
Diagnostic cadence & Every $4$ steps \\
Downstream benchmarks & 8 \texttt{lm-eval-harness} tasks (full splits, zero-shot, BOS-prefixed) \citep{gao2024evalharness} \\
\bottomrule
\end{tabular}
\end{table}

\begin{table}[t]
\centering
\scriptsize
\caption{Complete 3-stage $20\text{B}$-token curriculum. All 27 sources are independently globally shuffled (seed $42$), exact-deduplicated within and across sources, and 13-gram decontaminated against 12 benchmark splits. Stages~0 and~1 transition smoothly over their final $10\%$ of tokens, and $0.1\%$ of each source's shuffled rows are held out for validation where applicable.}
\label{tab:appendix_dataset}
\setlength{\tabcolsep}{4pt}
\begin{tabular}{@{}llrrr@{}}
\toprule
\textbf{Source} & \textbf{Domain / Citation} & \textbf{Stage 0} & \textbf{Stage 1} & \textbf{Stage 2} \\
                &                            & \textbf{(13.2B)} & \textbf{(6.0B)}  & \textbf{(0.8B)}  \\
\midrule
\multicolumn{5}{@{}l}{\textit{Pretraining Sources (18 sources; Stage 0 \& 1 val: 100\% FineWeb-Edu 0.1\% holdout)}} \\
FineWeb-Edu (sample-350BT) & Educational web \citep{penedo2024fineweb} & 70.4\% & 35.8\% & -- \\
Wikipedia (2023-11-01 en) & Encyclopedia \citep{wikimedia2023wikipedia} & 9.0\% & -- & -- \\
Project Gutenberg English & Books \citep{sedthh2023gutenberg} & 0.6\% & -- & -- \\
GitHub Code Clean (10 langs)\textsuperscript{\dag} & Code \citep{codeparrot2022githubcodeclean} & 12.0\% & 28.7\% & -- \\
mini-peS2o & Scientific papers \citep{soldaini2023pes2o} & 3.0\% & 9.2\% & -- \\
Common Pile arXiv (filtered) & Scientific preprints \citep{kandpal2025commonpile} & 2.0\% & 6.1\% & -- \\
OpenWebMath & Mathematical web \citep{paster2024openwebmath} & 3.0\% & 9.0\% & -- \\
TinyGSM-Mind & Grade-school math \citep{ostapeno2025tinygsm} & -- & 6.7\% & -- \\
Proof-Pile-2 (Algebraic Stack) & Formal math \citep{azerbayev2024llemma} & -- & 4.5\% & -- \\
\midrule
\multicolumn{5}{@{}l}{\textit{Instruction-Tuning Sources (9 sources; Stage 2 val: matched mix excluding ultra-small splits\textsuperscript{\ddag})}} \\
Nemotron-SFT-Chat-v2 (reasoning off) & Multi-turn chat \citep{nvidia2025nemotronchat} & -- & -- & 50.00\% \\
OpenCodeInstruct (passed tests) & Code instruct \citep{ahmad2025opencodeinstruct} & -- & -- & 32.40\% \\
MetaMathQA & Math reasoning \citep{yu2024metamath} & -- & -- & 6.20\% \\
Orca-Math-200k & Grade-school math \citep{mitra2024orcamath} & -- & -- & 4.20\% \\
SlimOrca-Dedup & General instruct \citep{lian2023slimorcadedup} & -- & -- & 4.20\% \\
WizardLM Evol-Instruct v2 & Complex instruct \citep{xu2024wizardlm,wizardlm2023dataset} & -- & -- & 2.10\% \\
Evol-Instruct-Code-80k & Code instruct \citep{nickrosh2023evolcode} & -- & -- & 0.65\% \\
ShareGPT Vicuna (filtered) & Multi-turn chat \citep{anon2023sharegpt} & -- & -- & 0.21\% \\
CodeAlpaca-20k & Code instruct \citep{sahil2023codealpaca} & -- & -- & 0.04\% \\
\midrule
\textbf{Total} & \textbf{27 sources (18 pretrain + 9 instruct)} & \textbf{100.0\%} & \textbf{100.0\%} & \textbf{100.0\%} \\
\bottomrule
\end{tabular}

\vspace{4pt}
\parbox{\textwidth}{\scriptsize
\textsuperscript{\dag}10 per-language sources (Stage 0 / Stage 1): Python (4.0/9.6\%), JavaScript (2.4/5.7\%), TypeScript (1.2/2.9\%), Java (1.2/2.9\%), C++ (1.0/2.3\%), Go (0.8/2.0\%), Shell (0.5/1.1\%), SQL (0.4/0.9\%), HTML (0.3/0.9\%), Rust (0.2/0.4\%).
\textsuperscript{\ddag}Stage 2 validation omits CodeAlpaca-20k and ShareGPT Vicuna ($<8$ held-out rows), assigning their $0.25\%$ weight to Nemotron-SFT-Chat-v2 ($50.25\%$).
Decontamination removes exact 13-gram overlaps (threshold $0.0$) against 12 benchmark splits: LAMBADA \citep{paperno2016lambada}, PIQA \citep{bisk2020piqa}, ARC-Easy/Challenge \citep{clark2018arc}, SciQ \citep{welbl2017sciq}, HellaSwag \citep{zellers2019hellaswag}, WinoGrande \citep{sakaguchi2021winogrande}, MMLU \citep{hendrycks2021mmlu}, GSM8K \citep{cobbe2021gsm8k}, MATH \citep{hendrycks2021math}, HumanEval \citep{chen2021humaneval}, and MBPP \citep{austin2021mbpp}.}
\end{table}

\subsection{Shared Architecture-Agnostic Backbone and Training Optimizations}
\label{app:backbone_optimizations}

All three regimes (\nostate{}, \neumannfour{}, and \bptt{}) share an identical backbone and training stack so that differences isolate inter-token state carry and backward solver choice. Attention layers use hybrid Grouped-Query Attention \citep{ainslie2023gqa} with group size $g{=}4$ and head dimension $d_h{=}64$ (preserved when the Core doubles width and head count). The Prelude uses sliding-window attention ($\Wsw{=}256$, \citealt{beltagy2020longformer}), while the Core and Coda repeat a $[\text{dense}, \text{sliding}, \text{sliding}]$ pattern (every third layer is dense). Sliding layers include a learned FP32 per-head virtual attention sink bias $\exp(b^{\mathrm{sink}}_h)$ in the softmax denominator with a zero value vector (cf.\ \citealt{xiao2024streamingllm}), keeping local RoPE distances strictly within $[0, \Wsw{-}1]$ without extra KV tokens. Attention uses Q/K projection biases and RoPE with base $50{,}000$ \citep{su2024roformer}. Each block uses Sandwich RMSNorm \citep{zhang2019rmsnorm, geiping2025scaling} with inverse-square-root depth residual scaling $\alpha = 1/\sqrt{\Lpre + \Lcore + \Lcoda}$, $4{\times}$ SwiGLU MLPs \citep{shazeer2020glu}, $\sqrt{d}$-scaled tied embeddings padded from $32{,}002$ to $32{,}768$ for Tensor-Core alignment, and truncated-normal initialization ($\pm 3\sigma$, \citealt{takase2025spike}).

For memory efficiency without altering optimization dynamics, all runs use \texttt{bf16-mixed} precision with FP32 master weights and gradients, keeping the Prelude and Coda residual streams in FP32 while casting the Core residual stream (Core RMSNorm outputs) to BF16 under autocast (with FP32 norm weights and FP32 normalization statistics). Output cross-entropy is computed through a chunked linear LM head that avoids materializing full $(B \cdot T \times 32{,}768)$ FP32 logits while producing identical loss and gradients. All models train with \texttt{ELLISAdam8bit} (our 8-bit Adam variant combining \texttt{atan2} updates, per-tensor RMS update clipping, and decoupled weight decay; \citealt{dettmers2022adam8bit, everett2024scaling, loshchilov2019adamw}) and exact per-supervised-token loss weighting across packed sequences. Specifically, \texttt{ELLISAdam8bit} keeps 8-bit quantized moments on weight matrices (retaining FP32 moments on the tied embedding table and tensors with fewer than $4{,}096$ elements), scales each tensor's step size by $1 / \max\!\big(1,\, \mathrm{RMS}(g / \sqrt{v})\big)$, updates parameters via $\mathrm{atan2}(m,\, \sqrt{v}/\sqrt{1-\beta_2^t})$, and applies decoupled weight decay $\theta \gets \theta \cdot \big(1 - (\mathrm{lr} / \mathrm{lr}_{\mathrm{ref}})\,\mathrm{wd}\big)$ with $\mathrm{wd}{=}4{\times}10^{-5}$ and $\mathrm{lr}_{\mathrm{ref}}{=}10^{-4}$ (equivalent to AdamW $\lambda{=}0.4$, disabled on biases and norms).

\clearpage
\section{Solver Numerical Verification, FP8-KV Fidelity, and Compute Breakdown}
\label{app:solver_verification}

Table~\ref{tab:solver_verification} verifies gradient agreement against naive sequential autograd (Panel~a), dynamic FP8~E4M3 KV state-recording fidelity (Panel~b), analytic per-token FLOPs (Panel~c), and live $35\text{M}$ prefill versus decode latency (Panel~d). For the analytic FLOPs in Panel~c and Figure~\ref{fig:wallclock_crossover}a,c, we count standard $2MNK$ matrix multiplications across all linear projections and the tied vocabulary head, plus exact causal attention ($4 d_{\mathrm{layer}} \bar{L}_{\text{attend}}$ at $T{=}2{,}048$, where $d_{\mathrm{layer}}{=}d$ in Prelude/Coda and $2d$ in the Core, and $\bar{L}_{\text{attend}}$ is computed exactly for dense and $\Wsw{=}256$ sliding layers). Following standard FlashAttention-2 accounting \citep{dao2024flashattention2}, backward passes count $2{\times}$ forward FLOPs for linear layers ($1{\times}\,dX + 1{\times}\,dW$) and $2.5{\times}$ for attention. Because chunked multi-microbatch training runs Phase~1 Prelude under \texttt{no\_grad} and recomputes differentiable Prelude per micro-batch in Phase~2 (\neumannfour{}) or Phase~4 (\bptt{}), relative to \nostate{} (one outer and one Core forward-backward pass), \neumannfour{} adds Phase~1 (Prelude and Core forward) plus $3$ input-only $dX$ Core hops, while \bptt{} adds Phase~1, Phase~2 (Core forward caching $\mathbf{K}, \mathbf{V}, \mathbf{O}, \mathrm{LSE}$), and Phase~3 (recomputing $\mathbf{Q}$, output projection, and MLP alongside Core $dX$ and reverse attention).
\begin{table}[t]
\centering
\scriptsize
\caption{Numerical verification and compute breakdown of \modelname{} solvers. \textbf{(a)}~Gradient agreement against naive sequential autograd on synthetic random packed 35M sequences ($T{=}64$, two packed docs of length $40$ and $24$, uniform random tokens and labels) in FP32 and BF16-mixed. \textbf{(b)}~Dynamic FP8~E4M3 vs.\ BF16 KV state-recording fidelity on synthetic random sequences in BF16-mixed ($T \in \{256,\dots,2048\}$; real FineWeb-Edu checks appear in Table~\ref{tab:pass1_probes}). \textbf{(c)}~Analytic FLOPs/token at $T{=}2{,}048$ (identical model forward across regimes). \textbf{(d)}~Live 35M prompt-prefill vs.\ 1-token KV-cached decode latency.}
\label{tab:solver_verification}

\textbf{(a) Gradient Exactness vs.\ Naive Sequential Autograd (35M, $T{=}64$, packed docs $[40, 24]$)}\\[2pt]
\setlength{\tabcolsep}{4.5pt}
\begin{tabular}{@{}lcccccc@{}}
\toprule
\textbf{Solver Regime} & \multicolumn{3}{c}{\textbf{FP32 (Strict IEEE)}} & \multicolumn{3}{c}{\textbf{BF16-Mixed}} \\
\cmidrule(lr){2-4}\cmidrule(lr){5-7}
 & \textbf{Rel.\ $\ell_2$} & \textbf{Core Rel.\ $\ell_2$} & \textbf{Cosine} & \textbf{Rel.\ $\ell_2$} & \textbf{Core Rel.\ $\ell_2$} & \textbf{Cosine} \\
\midrule
\bptt{} (BF16/FP32-KV) & $2.66\!\times\!10^{-6}$ & $2.57\!\times\!10^{-6}$ & $1.000000$ & $0.039$ & $0.039$ & $0.999234$ \\
\bptt{} (FP8-KV) & -- & -- & -- & $0.061$ & $0.060$ & $0.998222$ \\
\neumann{} ($W{=}1$, stop-grad) & $0.678$ & $0.676$ & $0.735550$ & $0.677$ & $0.675$ & $0.736172$ \\
\neumann{} ($W{=}2$) & $0.440$ & $0.444$ & $0.898238$ & $0.439$ & $0.443$ & $0.898784$ \\
\neumann{} ($W{=}3$) & $0.275$ & $0.280$ & $0.961516$ & $0.277$ & $0.280$ & $0.960957$ \\
\neumannfour{} ($W{=}4$, BF16/FP32-KV) & $0.170$ & $0.172$ & $0.985509$ & $0.174$ & $0.174$ & $0.984905$ \\
\neumannfour{} ($W{=}4$, FP8-KV) & -- & -- & -- & $0.183$ & $0.187$ & $0.983071$ \\
\neumann{} ($W{=}8$) & $0.029$ & $0.029$ & $0.999595$ & $0.048$ & $0.048$ & $0.998850$ \\
\neumann{} ($W{=}16$) & $5.92\!\times\!10^{-4}$ & $6.16\!\times\!10^{-4}$ & $1.000000$ & $0.038$ & $0.039$ & $0.999273$ \\
\bottomrule
\end{tabular}

\vspace{5pt}
\textbf{(b) Dynamic FP8~E4M3 KV vs.\ BF16 KV State-Recording Fidelity (35M, BF16-Mixed; timing $B{=}32$)}\\[2pt]
\setlength{\tabcolsep}{5pt}
\begin{tabular}{@{}rcccccc@{}}
\toprule
\textbf{Seq.\ $T$} & \textbf{State Rel.\ $\ell_2$} & \textbf{State Cos.} & \textbf{$|\Delta \mathcal{L}|$} & \textbf{\neumannfour{} Grad Cos.} & \textbf{KV Mem.} & \textbf{Rec.\ Speedup} \\
\midrule
$256$ & $0.023$ & $0.999739$ & $4.15\!\times\!10^{-3}$ & $0.999230$ & $0.531\times$ & $0.96\times$ \\
$512$ & $0.022$ & $0.999748$ & $7.09\!\times\!10^{-3}$ & $0.999382$ & $0.531\times$ & $1.00\times$ \\
$1024$ & $0.022$ & $0.999754$ & $3.70\!\times\!10^{-3}$ & $0.999581$ & $0.531\times$ & $1.06\times$ \\
$2048$ & $0.020$ & $0.999802$ & $2.11\!\times\!10^{-3}$ & $0.999852$ & $0.531\times$ & $1.10\times$ \\
\bottomrule
\end{tabular}

\vspace{5pt}
\textbf{(c) Analytic Compute Breakdown at $T{=}2048$, $W{=}4$ (GFLOPs/token; Model Forward Identical Across Regimes)}\\[2pt]
\setlength{\tabcolsep}{4.5pt}
\begin{tabular}{@{}lcccccc@{}}
\toprule
\textbf{Scale} & \textbf{Non-Emb.} & \textbf{Model Fwd} & \textbf{\nostate{}} & \textbf{\neumannfour{}} & \textbf{\bptt{}} & \textbf{Solver Ratio} \\
 & \textbf{Params} & \textbf{(Identical)} & \textbf{Train} & \textbf{Train ($\times$\nostate{})} & \textbf{Train ($\times$\nostate{})} & \textbf{(\bptt{}/\neumannfour{})} \\
\midrule
35M & $26.63\text{M}$ & $0.078$ & $0.238$ & $0.477$ ($2.01\times$) & $0.451$ ($1.90\times$) & $0.95\times$ \\
125M & $106.47\text{M}$ & $0.262$ & $0.795$ & $1.646$ ($2.07\times$) & $1.590$ ($2.00\times$) & $0.97\times$ \\
\bottomrule
\end{tabular}

\vspace{5pt}
\textbf{(d) Live 35M Inference Latency (BF16, $B{=}1$, NVIDIA GeForce RTX 4090): Prefill vs.\ 1-Token KV Decode}\\[2pt]
\setlength{\tabcolsep}{4.0pt}
\begin{tabular}{@{}rcccccc@{}}
\toprule
\textbf{Prompt $T$} & \textbf{\nostate{} Prefill} & \textbf{\modelname{} Prefill} & \textbf{Prefill} & \textbf{\nostate{} Decode} & \textbf{\modelname{} Decode} & \textbf{CG Decode (NS / \modelname{})} \\
 & \textbf{(ms, par.)} & \textbf{(ms, seq.\ CG)} & \textbf{Ratio} & \textbf{(ms/tok, eager)} & \textbf{(ms/tok, eager)} & \textbf{(ms/tok, ratio)} \\
\midrule
$128$ & $4.27$ & $22.98$ & $5.4\times$ & $8.46$ & $8.08$ ($0.95\times$) & $0.82$ / $0.83$ ($1.01\times$) \\
$512$ & $4.48$ & $82.40$ & $18.4\times$ & $8.64$ & $8.23$ ($0.95\times$) & $0.84$ / $0.84$ ($1.00\times$) \\
$1024$ & $4.34$ & $161.18$ & $37.2\times$ & $8.68$ & $8.27$ ($0.95\times$) & $0.84$ / $0.84$ ($1.00\times$) \\
$2048$ & $4.37$ & $318.65$ & $72.9\times$ & $8.69$ & $8.27$ ($0.95\times$) & $0.83$ / $0.84$ ($1.01\times$) \\
\bottomrule
\end{tabular}
\end{table}

\subsection{Negative Results: Parallelizing Phase~1 Beyond Plain \texorpdfstring{$K{=}12$}{K=12} Picard/Jacobi}
\label{app:pass1_negative_results}

Parallelizing Phase~1 state recording is fundamentally harder than parallelizing Phase~3 backpropagation. Phase~3 (\neumannfour{}) solves a \emph{linear} VJP anchored on-manifold at the sequentially recorded incoming-state trajectory $\Sin^\star$, so $W{=}2$--$4$ ($1$--$3$ parallel state-carry hops) already recover $96\%$--$100\%$ of the $W{=}4$ loss gain (matching exact \bptt{}). By contrast, Phase~1 solves a \emph{nonlinear} fixed point $\Sin = \shiftop\!\left(\corefn^{\text{state}}(X, \Sin)\right)$ starting from $\Sin^{(0)} = \mathbf{0}$ ($100\%$ initial error), where $\corefn^{\text{state}}$ denotes the state-output half of $\corefn$. Any state residual above roughly $2\%$--$3\%$ pushes Phases~2--4 off-manifold and amplifies by $4\times$--$5\times$ in Core parameter gradients.

Table~\ref{tab:pass1_probes} benchmarks candidate parallel Phase~1 approximations against our production exact FP8-KV bar ($<2.0\%$ state relative $\ell_2$ error and $>0.997$ Core gradient cosine similarity) on four unseen $T{=}2{,}048$ FineWeb-Edu documents. On freshly initialized step-0 weights, plain Picard iteration \citep{song2021parallel, shih2023parallel} diverges monotonically from $99.99\%$ ($K{=}3$) to $129.90\%$ ($K{=}12$) state error, ruling it out for training from step~0. On a trained $35\text{M}$ \neumannfour{} checkpoint, small-$K$ Picard ($K{=}3$--$8$) leaves $6.85\%$--$38.42\%$ state error and requires $K{=}12$--$16$ passes to match FP8-KV fidelity ($2.01\% \to 1.07\%$). Damping slows convergence, over-relaxation saves less than half a pass, and prelude warm-starts degrade accuracy because shifted prelude states are nearly orthogonal to $\Sin^\star$. Per-document Type-II Anderson acceleration \citep{walker2011anderson} performs worse than plain Picard at both $K{=}6$ and $K{=}12$, while parallel Newton methods such as DEER \citep{lim2024deer} and associative prefix scans are blocked by dense causal attention coupling across all prior tokens. Independent sequence chunking ($74.32\%$ error) and coarse-KV hybrid chunking ($19.79\%$--$42.62\%$ error across $c{=}1$--$3$ coarse passes, with $c{=}2$--$3$ shown in Table~\ref{tab:pass1_probes}) fail due to global attention layers, and Block-Jacobi either misses the fidelity bar (block size $m{=}8$) or requires $r \times m = 128$--$192$ sequential token steps ($m{=}32$, $r \in \{4,6\}$ rounds) plus full KV cache, slower than batched exact Phase~1 at $T{=}2{,}048$. Consequently, exact batched FP8-KV Phase~1 remains optimal for $T{=}2{,}048$ training, whereas plain $K{=}12$ Picard is the simplest winner for single-prompt inference prefill and potential long-context ($T \ge 16\text{K}$) extension on stabilized weights.

\IfFileExists{tables/tab_pass1_probes.tex}{\begin{table}[t]
\centering
\scriptsize
\caption{Phase-1 state-recording approximation probes on a pretrained $35\text{M}$ \neumannfour{} checkpoint (top) and a freshly initialized step-0 model (bottom) ($B{=}4$ unseen $T{=}2{,}048$ FineWeb-Edu validation documents, \texttt{bf16-mixed}, measured against exact BF16-KV sequential Phase~1 and exact \neumannfour{} gradients). The fidelity bar matches production exact FP8-KV Phase~1 ($<2.0\%$ state relative $\ell_2$ error and $>0.997$ core gradient cosine similarity). All sub-12-pass parallel alternatives fail on pretrained weights, and freshly initialized step-0 weights diverge monotonically with $K$ under plain Picard ($99.99\% \to 129.90\%$). Here $K$ counts Phase-1 parallel state-update passes (whereas inference \texttt{Picard-}$K$ runs $K{-}1$ state-update passes plus $1$ output pass).}
\label{tab:pass1_probes}
\setlength{\tabcolsep}{2.4pt}
\begin{tabular}{@{}llrrrrrc@{}}
\toprule
\textbf{Method} & \textbf{Budget} & \textbf{State Err} & \textbf{Late-Half} & \textbf{$|\Delta \mathcal{L}|$} & \textbf{Core Grad Cos} & \textbf{Core Grad Err} & \textbf{Bar} \\
\midrule
\multicolumn{8}{@{}l}{\textbf{Pretrained $35\text{M}$ \neumannfour{} checkpoint (step~38{,}146; stabilized latent state)}} \\
\midrule
Exact Phase 1 (FP8-KV) & 1x seq (FP8-KV) & \textbf{1.67\%} & 1.70\% & 0.0004 & \textbf{0.9996} & 2.8\% & \textbf{Pass} \\
\midrule
Plain Picard (K=3) & 3 par. & 38.42\% & 39.94\% & 0.1808 & 0.4023 & 235.4\% & Fail \\
Plain Picard (K=4) & 4 par. & 27.15\% & 28.70\% & 0.0922 & 0.6085 & 143.8\% & Fail \\
Plain Picard (K=6) & 6 par. & 13.59\% & 14.72\% & 0.0253 & 0.8776 & 59.7\% & Fail \\
Plain Picard (K=8) & 8 par. & 6.85\% & 7.48\% & 0.0088 & 0.9689 & 27.2\% & Fail \\
Plain Picard (K=10) & 10 par. & 3.59\% & 3.88\% & 0.0031 & 0.9924 & 12.9\% & Fail \\
Plain Picard (K=12) & 12 par. & 2.01\% & 2.11\% & 0.0014 & 0.9983 & 6.0\% & Fail \\
Plain Picard (K=16) & 16 par. & \textbf{1.07\%} & 1.07\% & 0.0003 & \textbf{0.9997} & 2.3\% & \textbf{Pass} \\
Damped Picard ($\gamma{=}0.70$, K=6) & 6 par. & 20.46\% & 21.50\% & 0.0504 & 0.7337 & 98.9\% & Fail \\
Over-relaxed Picard ($\gamma{=}1.15$, K=6) & 6 par. & 12.55\% & 13.40\% & 0.0221 & 0.9107 & 49.0\% & Fail \\
Prelude warm-start (K=6) & 6 par. & 15.08\% & 16.18\% & 0.0268 & 0.8483 & 66.8\% & Fail \\
Anderson AA(m=3, cold, K=6) & 6 par. + LS & 15.53\% & 16.72\% & 0.0322 & 0.8376 & 71.7\% & Fail \\
Anderson AA(m=3, warm=2, K=12) & 12 par. + LS & 2.30\% & 2.42\% & 0.0014 & 0.9975 & 7.4\% & Fail \\
Independent chunking (R=256) & 512+256 seq & 74.32\% & 85.29\% & 0.7444 & 0.1445 & 508.1\% & Fail \\
HybridGlobalKV (c=2, R=32) & 2 coarse + 64 seq & 29.39\% & 31.71\% & 0.1081 & 0.5233 & 178.2\% & Fail \\
HybridGlobalKV (c=3, R=32) & 3 coarse + 64 seq & 19.79\% & 21.40\% & 0.0527 & 0.7261 & 104.1\% & Fail \\
Block-Jacobi (m=8, r=4) & 4x (8-tok) & 4.16\% & 4.64\% & 0.0040 & 0.9860 & 17.9\% & Fail \\
Block-Jacobi (m=32, r=4) & 4x (32-tok) & \textbf{1.60\%} & 1.87\% & 0.0004 & \textbf{0.9986} & 5.6\% & \textbf{Pass} \\
Block-Jacobi (m=32, r=6) & 6x (32-tok) & \textbf{1.02\%} & 1.03\% & 0.0000 & \textbf{0.9998} & 2.0\% & \textbf{Pass} \\
\midrule
\multicolumn{8}{@{}l}{\textbf{Freshly initialized $35\text{M}$ model (step~0; random initialization)}} \\
\midrule
Plain Picard (K=3) & 3 par. & 99.99\% & 100.00\% & 0.0045 & 0.3046 & 95.6\% & Fail \\
Plain Picard (K=6) & 6 par. & 103.67\% & 103.70\% & 0.0043 & 0.3032 & 96.2\% & Fail \\
Plain Picard (K=8) & 8 par. & 113.02\% & 113.11\% & 0.0029 & 0.2800 & 99.2\% & Fail \\
Plain Picard (K=12) & 12 par. & 129.90\% & 130.47\% & 0.0011 & 0.2612 & 106.1\% & Fail \\
\midrule
DEER / assoc.\ scan \citep{lim2024deer} & Dense Jacobian & \multicolumn{5}{c}{\textit{Inapplicable (dense causal KV + nonlinear Sandwich blocks)}} & N/A \\
\bottomrule
\end{tabular}
\end{table}
}{}

\subsection{Context-Length Scaling: Training and Inference From 512 to 128K Tokens}
\label{app:context_scaling}

\begin{figure}[t]
\centering
\includegraphics[width=\linewidth]{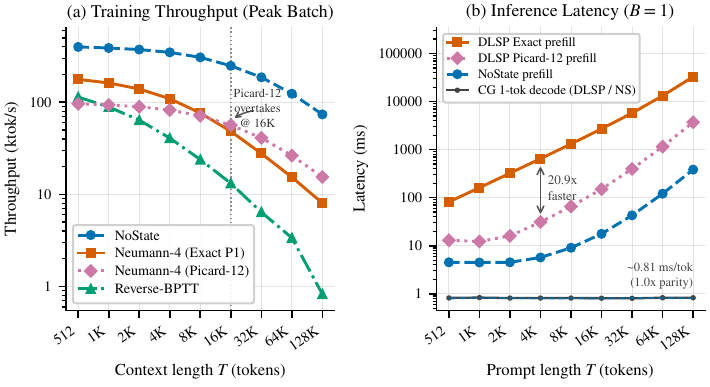}
\caption{Iso-hardware RTX~4090 context-length scaling ($512 \to 128\text{K}$ tokens, $35\text{M}$, \texttt{bf16-mixed}). \textbf{(a)}~Peak-batch training throughput, where exact Phase~1 (\neumannfour{}) wins at standard $T \le 8\text{K}$ and parallel \texttt{Picard-12} overtakes at $T \ge 16\text{K}$. \textbf{(b)}~$B{=}1$ inference latency, where \texttt{Picard-12} cuts prompt prefill latency by $6.3\times$--$20.9\times$ over exact sequential prefill ($8.8\times$--$20.9\times$ for $T \ge 1\text{K}$) while CUDA-Graph 1-token KV decode stays flat at $\approx 0.81\,\text{ms/tok}$ ($1.0\times$ parity with \nostate{}).}
\label{fig:context_scaling}
\end{figure}

\begin{table}[t]
\centering
\scriptsize
\caption{Iso-hardware RTX~4090 context-length scaling of the $35\text{M}$ model from $512$ to $131{,}072$ tokens (\texttt{bf16-mixed}, \texttt{torch.compile}). \textbf{(a)}~Training throughput in ktok/s shown as \emph{peak-batch} (\emph{docs$=1$}, parentheses omitted when peak batch is $\text{docs}{=}1$) with peak allocated VRAM (GiB) at peak batch, where \texttt{Picard-12} overtakes exact Phase~1 (\neumannfour{}) at $T \ge 16\text{K}$. \textbf{(b)}~$B{=}1$ inference prompt-prefill latency, \texttt{Picard-12} speedup over exact sequential prefill, CUDA-Graph 1-token KV decode latency, and isolated prefill peak allocated VRAM. Bold marks the faster of \neumannfour{} vs.\ \texttt{Picard-12} at peak batch in (a) and at $B{=}1$ in (b).}
\label{tab:context_scaling}

\textbf{(a) Training Throughput: Peak-Batch (and $\text{docs}{=}1$) in ktok/s \& Peak VRAM (35M, RTX~4090)}\\[2pt]
\setlength{\tabcolsep}{2.8pt}
\begin{tabular}{@{}rcccccc@{}}
\toprule
$T$ & \nostate{} & \neumannfour{} & \neumannfour{} (P12) & \bptt{} & P12 / Ex & VRAM (NS/N4/P12/BPTT, GiB) \\
\midrule
512 & 398.9 (101.4) & \textbf{177.5} (5.1) & 96.4 (17.8) & 114.1 (1.9) & 0.54$\times$ & 3.3 / 3.5 / 3.2 / 12.5 \\
1K & 388.5 (179.1) & \textbf{162.2} (5.7) & 93.6 (38.4) & 89.0 (1.9) & 0.58$\times$ & 3.3 / 3.5 / 3.2 / 12.0 \\
2K & 373.8 (231.7) & \textbf{139.5} (6.1) & 89.4 (63.6) & 64.0 (2.0) & 0.64$\times$ & 3.5 / 3.5 / 3.2 / 11.7 \\
4K & 348.3 (272.0) & \textbf{109.4} (6.0) & 82.4 (67.4) & 40.9 (1.9) & 0.75$\times$ & 3.3 / 3.5 / 3.2 / 11.6 \\
8K & 307.4 (278.3) & \textbf{76.5} (5.9) & 71.3 (65.6) & 23.9 (1.9) & 0.93$\times$ & 3.3 / 3.5 / 3.2 / 11.5 \\
16K & 248.8 (248.6) & 48.4 (5.7) & \textbf{56.5} (56.3) & 13.2 (1.8) & \textbf{1.17$\times$} & 3.5 / 3.5 / 3.2 / 11.5 \\
32K & 186.8 & 27.8 (5.0) & \textbf{41.0} (40.9) & 6.4 (1.5) & \textbf{1.48$\times$} & 6.0 / 6.1 / 5.8 / 11.6 \\
64K & 123.9 & 15.4 (4.1) & \textbf{26.4} & 3.4 (1.2) & \textbf{1.72$\times$} & 11.5 / 11.1 / 10.5 / 13.2 \\
128K & 73.8 & 8.1 (3.0) & \textbf{15.4} & 0.8 & \textbf{1.92$\times$} & 22.4 / 20.9 / 20.4 / 22.2 \\
\bottomrule
\end{tabular}

\vspace{6pt}
\textbf{(b) Inference Prefill Latency, CUDA-Graph Decode Parity \& Peak VRAM (35M, $B{=}1$, RTX~4090)}\\[2pt]
\setlength{\tabcolsep}{4.0pt}
\begin{tabular}{@{}rrrrrcc@{}}
\toprule
$T$ & NoState (ms) & Exact (ms) & Picard-12 (ms) & Picard vs.\ Exact & CG Decode (NS / DLSP, ms) & VRAM (NS / Ex / P12, GiB) \\
\midrule
512 & 4.51 & 81.76 & \textbf{12.96} & \textbf{6.3$\times$} & 0.80 / 0.82 & 0.21 / 0.22 / 0.21 \\
1K & 4.47 & 161.2 & \textbf{12.24} & \textbf{13.2$\times$} & 0.83 / 0.83 & 0.21 / 0.22 / 0.22 \\
2K & 4.51 & 322.9 & \textbf{15.99} & \textbf{20.2$\times$} & 0.81 / 0.81 & 0.24 / 0.22 / 0.24 \\
4K & 5.69 & 648.5 & \textbf{31.05} & \textbf{20.9$\times$} & 0.80 / 0.81 & 0.28 / 0.24 / 0.28 \\
8K & 9.04 & 1,312 & \textbf{65.50} & \textbf{20.0$\times$} & 0.80 / 0.81 & 0.36 / 0.27 / 0.37 \\
16K & 17.65 & 2,714 & \textbf{150.5} & \textbf{18.0$\times$} & 0.80 / 0.81 & 0.53 / 0.34 / 0.55 \\
32K & 42.84 & 5,759 & \textbf{396.1} & \textbf{14.5$\times$} & 0.81 / 0.80 & 0.87 / 0.49 / 0.91 \\
64K & 121.0 & 13,229 & \textbf{1,154} & \textbf{11.5$\times$} & 0.82 / 0.83 & 1.54 / 0.78 / 1.64 \\
128K & 383.0 & 32,850 & \textbf{3,713} & \textbf{8.8$\times$} & 0.80 / 0.82 & 2.89 / 1.36 / 3.08 \\
\bottomrule
\end{tabular}
\end{table}

\begin{figure}[t]
\centering
\includegraphics[width=\linewidth]{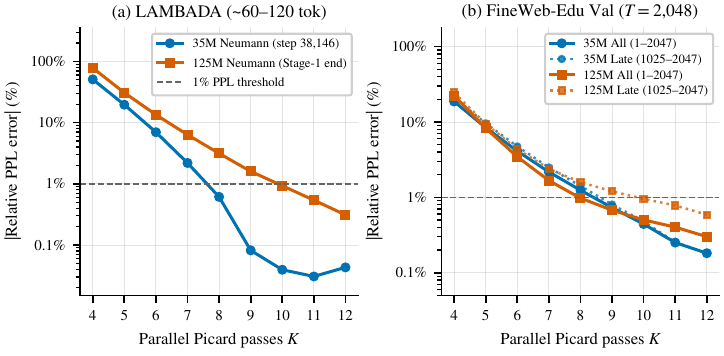}
\caption{Zero-retraining parallel Picard prompt-prefill convergence across $K \in \{4,\dots,12\}$ passes for \neumannfour{}-trained models (post-SFT step $38{,}146$ at $35\text{M}$ and pre-SFT Stage-1 end step $35{,}477$ at $125\text{M}$, \texttt{bf16-mixed}). \textbf{(a)}~Short-context LAMBADA ($N{=}5{,}153$, $\sim$60--120 tokens). \textbf{(b)}~Full trained-context held-out FineWeb-Edu validation ($32$ unbroken $T{=}2{,}048$ documents), reporting overall ($1$--$2047$) and late-half ($1025$--$2047$) relative PPL error against exact sequential prefill. Both regimes contract geometrically to $<0.35\%$ overall error by $K{=}12$.}
\label{fig:picard_convergence}
\end{figure}

\begin{table}[t]
\centering
\scriptsize
\caption{Zero-retraining parallel Picard prompt-prefill convergence across $K \in \{4,\dots,12\}$ passes for \neumannfour{}-trained models (post-SFT step $38{,}146$ at $35\text{M}$, where SFT shifts FineWeb-Edu PPL relative to Table~\ref{tab:main_results}; pre-SFT Stage-1 end step $35{,}477$ at $125\text{M}$, prior to Stage-2 LAMBADA gains in Table~\ref{tab:benchmarks}; \texttt{bf16-mixed}). \textbf{(a)}~Short-context LAMBADA ($N{=}5{,}153$, $\sim$60--120 tokens). \textbf{(b)}~Full trained-context held-out FineWeb-Edu validation ($32$ unbroken $T{=}2{,}048$ documents, $65{,}504$ predicted tokens), reporting overall and late-half (positions $1025$--$2047$) PPL delta, forward KL divergence $D_{\mathrm{KL}}(P_{\mathrm{exact}} \| P_K)$, and top-1 argmax agreement against exact sequential prefill. Both regimes contract geometrically to $<0.35\%$ overall PPL error and $\ge 98.0\%$ top-1 agreement by $K{=}12$. Bold highlights the default $K{=}12$ operating point.}
\label{tab:picard_prefill}

\textbf{(a) Short-Context \textsc{LAMBADA} ($N{=}5{,}153$, $\sim$60--120 tokens)}\\[2pt]
\setlength{\tabcolsep}{3.6pt}
\begin{tabular}{@{}rcccccccc@{}}
\toprule
& \multicolumn{4}{c}{\textbf{35M \neumannfour{} (step $38{,}146$)}} & \multicolumn{4}{c}{\textbf{125M \neumannfour{} (Stage-1 end)}} \\
\cmidrule(lr){2-5}\cmidrule(lr){6-9}
\textbf{Prefill Mode} & \textbf{PPL $\downarrow$} & \textbf{$\Delta$ PPL} & \textbf{Acc (\%)} & \textbf{$\Delta$ pp} & \textbf{PPL $\downarrow$} & \textbf{$\Delta$ PPL} & \textbf{Acc (\%)} & \textbf{$\Delta$ pp} \\
\midrule
Picard $K{=}4$ & 304.52 & $+51.00\%$ & 17.00 & $-3.18$ & 147.75 & $+78.35\%$ & 21.60 & $-5.03$ \\
Picard $K{=}5$ & 241.26 & $+19.63\%$ & 18.51 & $-1.67$ & 108.36 & $+30.81\%$ & 24.20 & $-2.43$ \\
Picard $K{=}6$ & 215.75 & $+6.98\%$ & 19.33 & $-0.85$ & 94.00 & $+13.47\%$ & 25.42 & $-1.20$ \\
Picard $K{=}7$ & 206.09 & $+2.19\%$ & 19.91 & $-0.27$ & 88.08 & $+6.33\%$ & 25.73 & $-0.89$ \\
Picard $K{=}8$ & 202.90 & $+0.61\%$ & 20.07 & $-0.12$ & 85.44 & $+3.14\%$ & 26.18 & $-0.45$ \\
Picard $K{=}9$ & 201.84 & $+0.08\%$ & 19.99 & $-0.19$ & 84.16 & $+1.59\%$ & 26.43 & $-0.19$ \\
Picard $K{=}10$ & 201.59 & $-0.04\%$ & 20.16 & $-0.02$ & 83.61 & $+0.93\%$ & 26.53 & $-0.10$ \\
Picard $K{=}11$ & 201.61 & $-0.03\%$ & 20.20 & $+0.02$ & 83.29 & $+0.54\%$ & 26.74 & $+0.12$ \\
Picard $K{=}12$ & \textbf{201.76} & $+0.04\%$ & \textbf{20.20} & $+0.02$ & \textbf{83.10} & $+0.31\%$ & \textbf{26.64} & $+0.02$ \\
\midrule
Exact (seq) & 201.67 & $0.00\%$ & 20.18 & $0.00$ & 82.84 & $0.00\%$ & 26.63 & $0.00$ \\
\bottomrule
\end{tabular}

\vspace{6pt}
\textbf{(b) Full Trained-Context Held-Out FineWeb-Edu Validation ($32 \times 2{,}047 = 65{,}504$ predicted tokens)}\\[2pt]
\setlength{\tabcolsep}{3.3pt}
\begin{tabular}{@{}rcccccccc@{}}
\toprule
& \multicolumn{4}{c}{\textbf{35M \neumannfour{} (Exact PPL 23.98)}} & \multicolumn{4}{c}{\textbf{125M \neumannfour{} (Exact PPL 14.20)}} \\
\cmidrule(lr){2-5}\cmidrule(lr){6-9}
\textbf{Prefill Mode} & \textbf{All $\Delta$\%} & \textbf{Late $\Delta$\%} & \textbf{KL} & \textbf{Top-1} & \textbf{All $\Delta$\%} & \textbf{Late $\Delta$\%} & \textbf{KL} & \textbf{Top-1} \\
\midrule
Picard $K{=}4$ & $+18.73\%$ & $+21.10\%$ & 0.2283 & 74.29\% & $+22.37\%$ & $+24.62\%$ & 0.2079 & 77.09\% \\
Picard $K{=}5$ & $+8.42\%$ & $+9.59\%$ & 0.1092 & 81.98\% & $+8.27\%$ & $+9.44\%$ & 0.0842 & 85.50\% \\
Picard $K{=}6$ & $+4.12\%$ & $+4.74\%$ & 0.0529 & 87.53\% & $+3.45\%$ & $+4.37\%$ & 0.0366 & 90.77\% \\
Picard $K{=}7$ & $+2.17\%$ & $+2.49\%$ & 0.0259 & 91.21\% & $+1.67\%$ & $+2.39\%$ & 0.0179 & 94.06\% \\
Picard $K{=}8$ & $+1.24\%$ & $+1.41\%$ & 0.0128 & 93.85\% & $+0.98\%$ & $+1.59\%$ & 0.0100 & 96.16\% \\
Picard $K{=}9$ & $+0.73\%$ & $+0.80\%$ & 0.0065 & 95.68\% & $+0.68\%$ & $+1.20\%$ & 0.0065 & 97.45\% \\
Picard $K{=}10$ & $+0.44\%$ & $+0.48\%$ & 0.0034 & 96.84\% & $+0.50\%$ & $+0.95\%$ & 0.0047 & 98.20\% \\
Picard $K{=}11$ & $+0.25\%$ & $+0.25\%$ & 0.0019 & 97.61\% & $+0.40\%$ & $+0.78\%$ & 0.0037 & 98.62\% \\
Picard $K{=}12$ & \textbf{$+0.18\%$} & $+0.18\%$ & 0.0011 & \textbf{98.04\%} & \textbf{$+0.30\%$} & $+0.59\%$ & 0.0028 & \textbf{98.85\%} \\
\midrule
Exact (seq) & $0.00\%$ & $0.00\%$ & 0.0000 & 100.0\% & $0.00\%$ & $0.00\%$ & 0.0000 & 100.0\% \\
\bottomrule
\end{tabular}
\end{table}

\IfFileExists{figures/fig_picard_timings.pdf}{%
\begin{figure}[t]
\centering
\includegraphics[width=\linewidth]{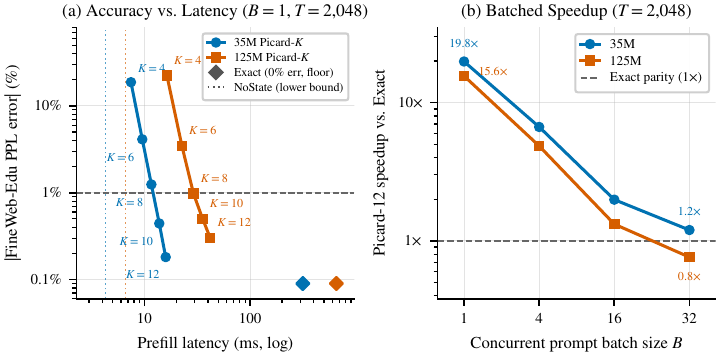}
\caption{Iso-hardware RTX~4090 parallel Picard prompt-prefill latency--accuracy Pareto frontier and batched serving speedup (\texttt{bf16-mixed}, \texttt{torch.compile}, \texttt{use\_cache=True}). \textbf{(a)}~Batch-1 $T{=}2{,}048$ prefill latency versus unseen FineWeb-Edu validation relative PPL error across $K \in \{4,6,8,10,12\}$, with \nostate{} lower-bound reference lines and exact sequential markers ($0.00\%$ error, placed at the bottom floor of the log axis for reference). \textbf{(b)}~\texttt{Picard-12} speedup over exact sequential prefill as concurrent prompt batch size scales from $B{=}1$ to $B{=}32$ at $T{=}2{,}048$ across $35\text{M}$ and $125\text{M}$.}
\label{fig:picard_timings}
\end{figure}
}{}

\IfFileExists{tables/tab_picard_timings.tex}{\begin{table}[t]
\centering
\scriptsize
\caption{Iso-hardware RTX~4090 (\texttt{bf16-mixed}, \texttt{torch.compile}, \texttt{use\_cache=True}) prompt-prefill timing sweep across Picard pass counts $K$ and concurrent batch sizes $B$. \textbf{(a)}~Batch-1 ($B{=}1$) prefill latency (ms) and \texttt{Picard-12} speedup over exact sequential \modelname{} across $T \in \{512, 2{,}048, 8{,}192\}$. \textbf{(b)}~Batched serving prefill ($T{=}2{,}048$, $B \in \{1, 4, 16, 32\}$), reporting latency (ms), \texttt{Picard-12} speedup vs.\ exact, serving throughput (ktok/s), and isolated peak allocated VRAM (GiB, \nostate{}/Exact/\texttt{Picard-12}). Bold marks the default $K{=}12$ point in (a) and the faster of Exact vs.\ \texttt{Picard-12} in (b). Separate benchmark sweeps exhibit $\sim$1--2\% run-to-run timing variance relative to Table~\ref{tab:rtx4090_timings}b.}
\label{tab:picard_timings}

\textbf{(a) Multi-$K$ Prompt Prefill Latency ($B{=}1$, ms, Single RTX~4090)}\\[2pt]
\setlength{\tabcolsep}{3.0pt}
\begin{tabular}{@{}llrrrrrrrr@{}}
\toprule
\textbf{Scale} & \textbf{$T$} & \textbf{NoState} & \textbf{Exact} & \textbf{$K{=}4$} & \textbf{$K{=}6$} & \textbf{$K{=}8$} & \textbf{$K{=}10$} & \textbf{$K{=}12$} & \textbf{P12 vs.\ Ex} \\
\midrule
\multirow{3}{*}{35M} & 512 & 4.45 & 80.74 & 7.09 & 8.32 & 9.70 & 11.09 & \textbf{12.51} & \textbf{6.46$\times$} \\
 & 2,048 & 4.30 & 315.5 & 7.47 & 9.56 & 11.65 & 13.83 & \textbf{15.91} & \textbf{19.8$\times$} \\
 & 8,192 & 9.01 & 1,289 & 24.41 & 34.69 & 44.96 & 55.26 & \textbf{65.57} & \textbf{19.7$\times$} \\
\midrule
\multirow{3}{*}{125M} & 512 & 4.40 & 165.5 & 6.94 & 8.74 & 10.62 & 12.53 & \textbf{14.34} & \textbf{11.5$\times$} \\
 & 2,048 & 6.62 & 654.9 & 16.33 & 22.66 & 29.15 & 35.54 & \textbf{42.02} & \textbf{15.6$\times$} \\
 & 8,192 & 20.03 & 2,635 & 63.51 & 92.52 & 121.1 & 149.8 & \textbf{179.3} & \textbf{14.7$\times$} \\
\bottomrule
\end{tabular}

\vspace{6pt}
\textbf{(b) Batched Serving Prefill ($T{=}2{,}048$, Single RTX~4090)}\\[2pt]
\setlength{\tabcolsep}{2.6pt}
\begin{tabular}{@{}lrrrrrrrrr@{}}
\toprule
\textbf{Scale} & \textbf{$B$} & \textbf{NS (ms)} & \textbf{Ex (ms)} & \textbf{P8 (ms)} & \textbf{P12 (ms)} & \textbf{P12 vs.\ Ex} & \textbf{Ex (ktok/s)} & \textbf{P12 (ktok/s)} & \textbf{VRAM (GiB)} \\
\midrule
\multirow{4}{*}{35M} & 1 & 4.30 & 315.5 & 11.65 & \textbf{15.91} & \textbf{19.8$\times$} & 6.49 & 129 & 0.24/0.22/0.24 \\
 & 4 & 7.66 & 354.6 & 36.64 & \textbf{53.21} & \textbf{6.66$\times$} & 23.1 & 154 & 0.36/0.27/0.37 \\
 & 16 & 23.09 & 411.8 & 140.1 & \textbf{207.5} & \textbf{1.98$\times$} & 79.6 & 158 & 0.87/0.49/0.92 \\
 & 32 & 45.48 & 504.3 & 284.9 & \textbf{421.7} & \textbf{1.20$\times$} & 130 & 155 & 1.54/0.79/1.64 \\
\midrule
\multirow{4}{*}{125M} & 1 & 6.62 & 654.9 & 29.15 & \textbf{42.02} & \textbf{15.6$\times$} & 3.13 & 48.7 & 0.76/0.72/0.76 \\
 & 4 & 17.82 & 763.4 & 106.7 & \textbf{157.3} & \textbf{4.85$\times$} & 10.7 & 52.1 & 1.01/0.83/1.03 \\
 & 16 & 66.59 & 849.8 & 434.6 & \textbf{644.1} & \textbf{1.32$\times$} & 38.6 & 50.9 & 2.02/1.26/2.11 \\
 & 32 & 131.5 & \textbf{980.3} & 867.4 & 1,288 & $0.76\times$ & 66.9 & 50.9 & 3.36/1.84/3.55 \\
\bottomrule
\end{tabular}
\end{table}
}{}

\end{document}